\RequirePackage{fix-cm}
\documentclass{article}

\makeatletter
\def\input@path{{icml2027/}}
\makeatother
\usepackage{microtype}
\usepackage{graphicx}
\usepackage{booktabs}
\usepackage{placeins}
\usepackage{amsmath,amssymb}
\usepackage[hyperfootnotes=false]{hyperref}
\let\preprintAddContentsLine\addcontentsline
\usepackage[preprint]{icml2027}
\let\addcontentsline\preprintAddContentsLine
\hypersetup{bookmarksdepth=2}
\usepackage{iftex}
\ifXeTeX
  \usepackage[no-math]{fontspec}
\fi

\icmltitlerunning{CytoMemOmics}
\newcommand{\correspondingEmail}{cy@pku.edu.cn}

\makeatletter
\ifdefined\ispreprint
  \hypersetup{pdfsubject={Preprint}}
  \renewcommand{\ICML@preprint}{\textit{Preprint.}}
  \newcommand{\preprintAffiliations}{%
    \begingroup
    \centering\footnotesize
    \forloop{@affilnum}{1}{\value{@affilnum} < \numexpr\value{@affiliationcounter}+1\relax}{%
      \textsuperscript{\arabic{@affilnum}}\,\csname @affilname\the@affilnum\endcsname\par
    }%
    \smallskip
    \text{gaoyuanpeng@stu.pku.edu.cn, \correspondingEmail}\par
    \textsuperscript{*}Corresponding author\par
    \endgroup
  }
  \renewcommand{\printAffiliationsAndNotice}[1]{%
    \global\icml@noticeprintedtrue
    {\let\thefootnote\relax\footnotetext{\Notice@String}}%
  }
\fi
\makeatother

\begin{document}
\raggedbottom

\twocolumn[
  \icmltitle{\textbf{CytoMemOmics: A Memory-Augmented Virtual Cell Agent \texorpdfstring{\\}{}for Multi-Omics Cytokine Perturbation Response Prediction}}

  \icmlsetsymbol{corresponding}{*}
  \begin{icmlauthorlist}
    \icmlauthor{Yuanpeng Gao}{sais}
    \icmlauthor{Chengpeng Hu}{scbb}
    \icmlauthor{Calvin Yu-Chian Chen}{gdkl,skl,corresponding}
  \end{icmlauthorlist}

  \icmlaffiliation{sais}{School of AI for Science, Peking University}
  \icmlaffiliation{scbb}{School of Chemical Biology and Biotechnology, Peking University}
  \icmlaffiliation{gdkl}{Guangdong Provincial Key Laboratory of AI for Science, School of AI for Science,
    Peking~University~Shenzhen~Graduate~School,~Shenzhen~518055,~China}
  \icmlaffiliation{skl}{State Key Laboratory of Natural and Biomimetic Drugs, Peking University}

  \icmlcorrespondingauthor{Calvin Yu-Chian Chen}{\correspondingEmail}
  \ifdefined\ispreprint\preprintAffiliations\fi
  \icmlkeywords{Perturbation prediction, single-cell genomics, multimodal learning}
  \vskip 0.3in
]
\printAffiliationsAndNotice{}

\begin{abstract}

Virtual cell models aim to predict how cells respond to perturbations.
Cytokine perturbations activate receptor-mediated signaling pathways that regulate gene expression and downstream protein changes, which are important to immune responses and intercellular communication.
Despite recent advances in predicting transcriptional responses, modeling how cytokine signals propagate and induce changes across modalities remains challenging.
Here, we introduce \mbox{\textbf{CytoMemOmics}}, a memory-augmented virtual cell agent for multi-omics cytokine perturbation response prediction.
\emph{Mechanism Memory} captures shared signaling mechanisms from biological priors and adapts signal propagation to the cellular context. \emph{Experiment Memory} retrieves and aggregates historical
experimental responses across donors and perturbation conditions
to guide response prediction.
Building on a multimodal Transformer, CytoMemOmics jointly predicts perturbation responses in the transcriptome, surface proteome, and secretome.
The agent selectively revises predictions using experimental evidence and can revisit Mechanism Memory based on feedback.
Across seven datasets spanning three modalities, CytoMemOmics achieves competitive or superior performance. 
On Parse10M, CytoMemOmics achieves a Pearson delta correlation of 0.862, outperforming all evaluated baselines.
Ablation studies further demonstrate the complementary contributions of the two memory modules.
\end{abstract}

\section{Introduction}
\label{sec:introduction}

Understanding and predicting cellular responses to perturbations is fundamental to elucidating disease mechanisms and identifying therapeutic targets.
Advances in high-throughput screening and single-cell sequencing have enabled systematic profiling of cellular responses to diverse perturbations, including genetic perturbations, drug treatments, and cytokine stimulation~\citep{replogle2022mapping,zhang2026tahoe,oesinghaus2025parse10m}.
However, the number of possible combinations of perturbations, donors, and cellular contexts far exceeds what can be measured experimentally.
Virtual cell models have therefore emerged as a promising approach to modeling cellular responses under unmeasured conditions~\citep{cui2024scgpt,bunne2023cellot,adduri2026state}.

Among these perturbations, cytokines play a central role in immune regulation, inflammation, and intercellular communication.
With the growing availability of large-scale cytokine perturbation datasets such as Parse10M~\citep{oesinghaus2025parse10m}, recent studies have made substantial progress in predicting transcriptional responses to cytokine stimulation~\citep{adduri2026state,yuan2026perturbdiff,zhang2026lingshu}.
However, cytokines can also alter how cells receive and transmit signals by changing the proteins they display on their surface and those they secrete. These changes may not be fully reflected in gene expression alone. 
We therefore aim to jointly predict responses across the transcriptome, cell-surface proteome, and secretome, which provides a more comprehensive understanding of how cytokines influence cellular function and communication.

Upon binding to specific cell-surface receptors, cytokines activate intracellular signaling proteins that relay signals to transcription factors and regulate gene expression, protein trafficking, and secretion~\citep{stark2018responses,spencer2006cytokine}. 
Different cytokines can activate shared signaling proteins through distinct receptors.
For a given cytokine, responses across molecular modalities may arise from a common signaling program.
The activity of these shared mechanisms, however, depends on the cellular context. 
Although previous studies have incorporated biological priors into perturbation prediction and signaling models~\citep{roohani2024gears,nilsson2022lembas,baghdassarian2026sclembas}, the reuse of signaling mechanisms across cytokine perturbations and modalities remains underexplored. 
The shared nature of these mechanisms suggests that they can be learned and retained across experiments, while their dependence on cellular context calls for selective retrieval. 
Drawing on advances in memory networks and graph-based retrieval~\citep{miller2016key,gutierrez2024hipporag,liu2025gmt}, we propose \emph{Mechanism Memory} to learn reusable signaling programs and adapt signal propagation to the cellular context.

Beyond shared signaling mechanisms, previous experiments provide complementary information for perturbation prediction. 
For example, even when a donor's response to a particular cytokine is unknown, responses to the same cytokine in other donors and to other cytokines in the target donor may be available. 
Recent studies have explored the retrieval and transfer of experimental responses across perturbations and cellular contexts~\citep{di2026ptrag,bi2026biomeme,brilli2026zo1}. 
We introduce \emph{Experiment Memory}, which organizes measured responses relative to matched controls into reusable records indexed by donor, perturbation, and experimental context. 
We weight each donor's records by their similarity to the query, then average the resulting estimates across donors.

The complementary roles of these two memories echo the distinction between procedural and episodic memory in cognitive architectures for language agents~\citep{sumers2023coala}. 
Even within the same experiment, retrieved evidence may be informative for some genes or proteins but less so for others. 
We therefore formulate memory-guided prediction as a sequential decision process. For each molecular feature, the agent selects relevant experimental evidence and decides whether and how much to revise its prediction. 
For features with substantial remaining discrepancies, the agent uses its initial adjustment and the residual disagreement as feedback to query \emph{Mechanism Memory} again. 
It then reassesses the experimental evidence and decides whether to retain or replace its previous revision.

In summary, we present \textbf{CytoMemOmics}, a memory-augmented virtual cell agent for multi-omics cytokine perturbation response prediction (Figure~\ref{fig:overview}).
Given a control cell population and a cytokine perturbation, a multimodal Transformer integrates molecular measurements with signaling information from \emph{Mechanism Memory} to predict changes in gene expression, cell-surface protein abundance, and protein secretion.
The agent selectively refines these predictions using evidence from \emph{Experiment Memory}. 
We train CytoMemOmics in two stages, first learning shared signaling mechanisms from large-scale transcriptomic data using Parse10M~\citep{oesinghaus2025parse10m} and subsequently extending them to multi-omics prediction through joint training across seven datasets.
Our contributions are summarized as below:
\begin{itemize}
  \item We formulate a unified task to jointly predict cytokine-induced changes across the transcriptome, cell-surface proteome, and secretome.
  \item We develop an agent that integrates Mechanism Memory and Experiment Memory to adapt shared signaling programs to cellular contexts and refine predictions using experimental evidence.
  \item We evaluate CytoMemOmics on seven datasets and achieve competitive or superior performance across three modalities, with a Pearson delta correlation of 0.862 on Parse10M.
\end{itemize}

\section{Related Work}
\label{sec:related-work}
\paragraph{Single-cell perturbation prediction.}
Single-cell perturbation models predict how a cell population responds to a given intervention based on measurements from control cells.
Early methods model perturbation effects in latent space~\citep{lotfollahi2019scgen,lotfollahi2023cpa}.
Population-level approaches model response distributions through optimal transport~\citep{bunne2023cellot}, flow matching~\citep{klein2025cellflow}, or functional diffusion~\citep{yuan2026perturbdiff}.
scGPT~\citep{cui2024scgpt} and STATE~\citep{adduri2026state} leverage pretrained cellular representations for perturbation prediction.
PerturbEnergy~\citep{yan2026perturbenergy} learns perturbation-specific representations through a conditional energy prior.
Beyond transcriptomics, MultiCPA~\citep{inecik2022multicpa} and MultiPert~\citep{zhao2026multipert} jointly predict RNA and cell-surface protein responses, while scAnyOmics~\citep{song2026scanyomics} explores cross-modal prediction and imputation.
\paragraph{Biological priors for perturbation modeling.}
Prior knowledge can help models generalize to unseen perturbations by capturing similarities between genes or compounds.
GEARS~\citep{roohani2024gears} exploits gene coexpression and functional similarity, while TxPert~\citep{wenkel2026txpert} integrates multiple biological knowledge graphs to represent perturbation targets.
Similarly, chemCPA~\citep{hetzel2022chemcpa} leverages molecular structures to predict responses to unseen drugs.
Regulatory interactions can also be inferred from single-cell expression data~\citep{jiang2026dspin} or genomic sequences~\citep{skok2026glmprior}.
Biological priors have also been incorporated into models of intracellular signaling.
LEMBAS~\citep{nilsson2022lembas} incorporates known signaling interactions into a recurrent neural network to predict transcription factor activity, and scLEMBAS~\citep{baghdassarian2026sclembas} extends this framework to capture context-dependent signaling at single-cell resolution.

\paragraph{Memory and retrieval in LLM agents and virtual cells.}
Memory enables LLM-based agents to retain and reuse information across interactions, supporting reasoning and decision-making.
CoALA~\citep{sumers2023coala} categorizes long-term memory into episodic memory, semantic memory, and procedural memory.
A-Mem~\citep{xu2025amem} organizes experiences into interconnected records that evolve over time, while Graph-as-Memory Tuning~\citep{liu2025gmt} enables language models to retrieve structured knowledge through cross-attention.
Recent studies have also explored retrieval for cellular response prediction.
PT-RAG~\citep{di2026ptrag} retrieves relevant perturbations conditioned on both the cellular state and the target perturbation.
BioMeme~\citep{bi2026biomeme} uses measured drug responses to predict cellular responses at higher doses, while Zo-1~\citep{brilli2026zo1} transfers responses from related perturbations across cellular contexts.

\section{Method}
\label{sec:method}
\begin{figure*}[t]
  \centering
  \includegraphics[width=\textwidth]{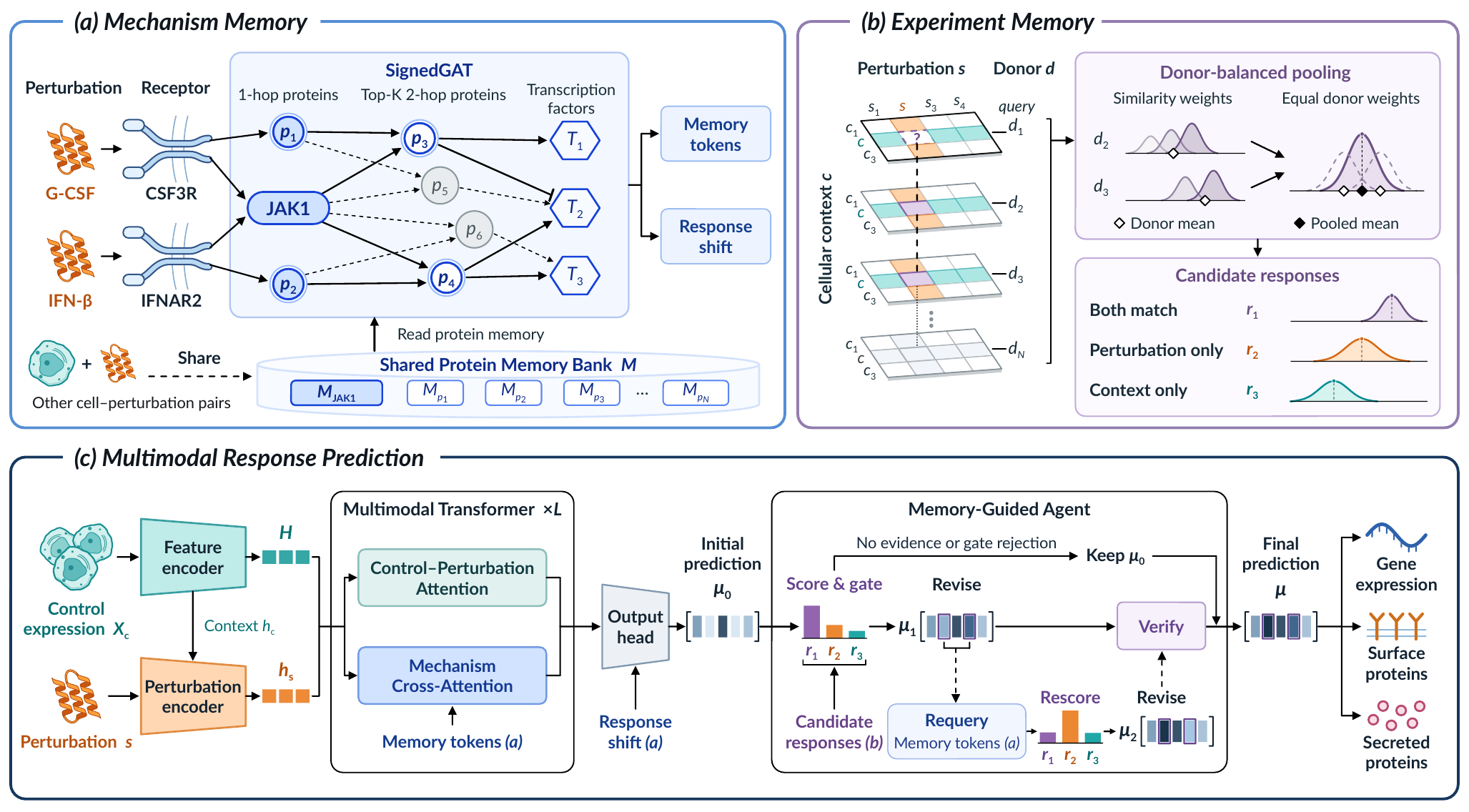}
\caption{\textbf{Overview of CytoMemOmics.}
\textbf{(a)}~Mechanism Memory adapts shared signaling
programs to the cellular context.
\textbf{(b)}~Experiment Memory aggregates historical
responses across donors and perturbations.
\textbf{(c)}~The multimodal decoder generates initial
predictions, which the agent selectively refines
using experimental evidence and feedback from
Mechanism Memory.}
  \label{fig:overview}
\end{figure*}

Figure~\ref{fig:overview} illustrates the overall architecture of CytoMemOmics.
We first formulate the prediction task and describe the encoding of control cells and perturbations (Secs.~\ref{sec:problem-formulation}--\ref{sec:observation-encoding}).
\emph{Mechanism Memory} retrieves and adapts shared signaling programs to the cellular context (Sec.~\ref{sec:mechanism-memory}), while \emph{Experiment Memory} retrieves relevant responses from previous experiments (Sec.~\ref{sec:experiment-memory}).
The multimodal decoder integrates molecular measurements with signaling information to generate initial predictions (Sec.~\ref{sec:multimodal-decoder}).
The agent selectively revises these predictions using experimental evidence and can revisit \emph{Mechanism Memory} to reassess its decisions (Sec.~\ref{sec:memory-agent}).
Finally, we describe the training objectives (Sec.~\ref{sec:training-objectives}).

\subsection{Problem Formulation}
\label{sec:problem-formulation}
Let $c$ denote the cellular context, characterized by cell type, tissue of origin, and experimental conditions.
Within a given context, let $X_c=\{x_i\}_{i=1}^{N_c}$ and $Y_{c,s}=\{y_{i'}\}_{i'=1}^{N_{c,s}}$ denote the control and perturbed cell populations, respectively, where $s$ denotes the cytokine perturbation.
The indices $i$ and $i'$ enumerate unpaired cells, and the two populations may differ in size.
Each cell has a molecular profile across the available modalities $m\in\mathcal M$, which may include RNA expression, cell-surface protein abundance and protein secretion.

Given $X_c$ and $s$, our goal is to predict the treated cell distribution $P_{c,s}$ following perturbation:
\begin{equation}
 \widehat P_{c,s}=\mathcal F_\theta(X_c,s).
\end{equation}
\subsection{Multimodal Observation Encoding}
\label{sec:observation-encoding}

\paragraph{Encoding the control population.}
Let $x_{ij}^{(m)}$ denote the measurement of gene or
protein $j$ in control cell $i$ under modality $m$.
We share the molecular embedding
$e_j^{\mathrm{mol}}=e_j^{\mathrm{learn}}+
W_{\mathrm{seq}}e_j^{\mathrm{seq}}$
across modalities, incorporating frozen
ESM C~\citep{candido2026esmc} sequence embeddings
when available.
An assay embedding $e_{\mathrm{assay}}$ distinguishes
measurement modalities.

We encode each measurement together with its mean and
standard deviation across matched controls into a value
embedding $v_{ij}^{(m)}$.
A shared encoder produces the feature~token
\begin{equation}
 h_{ij}^{(m)} =
 \operatorname{Encoder}\left(
 e_j^{\mathrm{mol}} + e_{\mathrm{assay}} + v_{ij}^{(m)}
 \right).
\end{equation}
With individual measurements masked, the same encoder
produces population tokens, which we pool across features
and modalities to obtain the cellular context
\mbox{representation $h_c$}.

\paragraph{Encoding the perturbation.}
For cytokine $s$, the representation
$u_s=u_s^{\mathrm{learn}}+
W_{\mathrm{pert}}[u_s^{\mathrm{seq}};u_s^{\mathrm{rec}}]$
combines a learned cytokine embedding with a shared
projection of the concatenated sequence and receptor
embeddings.
We derive $u_s^{\mathrm{rec}}$ from the ligand--receptor
graph by aggregating receptor embeddings with signed weights.

We condition the perturbation representation on the
cellular context:
\begin{equation}
 h_s = \operatorname{Encoder}_{\mathrm{pert}}
 (u_s,h_c,u_s\odot h_c),
\end{equation}
where $\odot$ denotes the Hadamard product.
The decoder receives $h_s$, while Mechanism Memory
takes $u_s$ and $h_c$ separately.
For combined perturbations, we average their tokens
for the decoder and retain separate signaling branches.

\subsection{Mechanism Memory}
\label{sec:mechanism-memory}

Cytokines acting through distinct receptors can share
downstream signaling proteins whose roles vary across
cellular contexts.
We introduce \emph{Mechanism Memory} to learn reusable
signaling programs from biological interactions.
For each cell, it retrieves a local signaling network
and adapts signal propagation to the cellular context
to predict responses across modalities.

\paragraph{Memory construction.}
We use OmniPath~\citep{turei2021omnipath} to construct a
directed signaling graph $\mathcal G=(\mathcal V,\mathcal E,\epsilon)$.
Its nodes $\mathcal V=\mathcal R\cup\mathcal P\cup\mathcal T$
comprise receptor subunits $\mathcal R$, intermediate signaling
proteins $\mathcal P$, and transcription factors (TFs) $\mathcal T$.
For each edge $(p,v)\in\mathcal E$, the sign $\epsilon_{pv}$
indicates inhibition ($-1$) or activation ($+1$).
Each signaling subunit within a receptor complex defines
a receptor branch $b$.

The memory bank $M=[M_p^\top]_{p\in\mathcal P}\in
\mathbb R^{|\mathcal P|\times D_{\mathrm{sig}}}$ stores one
trainable vector $M_p$ of dimension $D_{\mathrm{sig}}$ per
signaling protein. Receptor branches and modalities share
the same vector for each protein.
For example, the cytokines G-CSF and IFN-$\beta$ signal
through receptor complexes containing CSF3R and IFNAR2,
respectively.
Both receptor branches access the shared memory vector
$M_{\mathrm{JAK1}}$ (Figure~\ref{fig:overview}a).

To incorporate cell-specific molecular observations into
the signaling graph, we map feature tokens $h_{ij}$ to
protein nodes using molecular annotations and a learned
low-rank correction.
For simplicity, we omit the modality superscript $(m)$.
The local molecular evidence for protein $p$ in cell $i$
is given by
\begin{equation}
 \ell_{ip} =
 \sum_j \left(C_{pj}+(UV^\top)_{pj}\right)Wh_{ij},
 \label{eq:local-evidence}
\end{equation}
where $C$ encodes annotated feature--protein associations
and $W$ projects feature tokens into a shared representation
space.
The learned factors $U$ and $V$ capture additional
associations, allowing proteins without direct measurements
to receive indirect molecular evidence.

\paragraph{Context-dependent retrieval.}
To identify signaling proteins relevant to the current
cellular context, we retrieve a local signaling network
for each receptor branch.
We represent the signed signaling graph using three matrices $A$, $B$, and $T$, corresponding to receptor--protein, protein--protein, and protein--TF interactions, respectively.
For each receptor branch $b$, we retain all direct neighbors $\mathcal N_b=\{p:A_{bp}\ne 0\}$.
We also consider a candidate set $\mathcal C_b$ of proteins reachable in two hops, excluding direct neighbors and the receptor itself.
For each $p\in\mathcal C_b$, the net signed path strength is
$a_{bp}=\sum_{v\in\mathcal N_b}A_{bv}B_{vp}$.

To assess the relevance of each candidate, we construct
a query for receptor branch $b$ and a key for protein $p$
in cell $i$:
\begin{equation}
\begin{aligned}
 q_{ib} &= r_{ib}+W_c h_c,\\
 k_{ip} &= W_e\Bigl(e_p+\sum_t T_{pt}e_t\Bigr)
           +W_o\ell_{ip}.
\end{aligned}
\end{equation}
The receptor representation $r_{ib}$ integrates the perturbation representation $u_s$, receptor complex identity, and cell-specific receptor evidence.
Here, $e_p$ and $e_t$ denote the sequence embeddings of protein $p$ and downstream TF $t$, respectively, and $W_c$, $W_e$, and $W_o$ are learned projections.

\begingroup
\clubpenalty=10000\displaywidowpenalty=10000
We combine the prior path strength with the scaled cosine
similarity between the query and key to obtain the
retrieval~score:
\begin{equation}
 \omega_{ibp}=
 \log\max(|a_{bp}|,\varepsilon)
 +\sqrt{D_{\mathrm{sig}}}\cos(q_{ib},k_{ip}),
 \label{eq:protein-ranking}
\end{equation}
\endgroup
where $\varepsilon$ is a small positive constant for
numerical stability.
The retrieved protein set consists of all direct neighbors
and up to \(K\) highest-scoring two-hop candidates:
\begin{equation}
 \mathcal S_{ib}=\mathcal N_b\cup
 \operatorname{TopK}_{p\in\mathcal C_b}(\omega_{ibp}).
\end{equation}

\paragraph{Memory read and signal propagation.}
Once the local signaling network is retrieved, we use
the shared protein memory to modulate signal propagation
according to the cellular context.
For each protein $p\in\mathcal S_{ib}$, we integrate its
memory vector $M_p$ with its sequence embedding, local
molecular evidence, and cellular background:
\begin{equation}
 z_{ibp}=W_e e_p+W_o\ell_{ip}+W_{\rm bg}h_c+M_p.
 \label{eq:protein-read}
\end{equation}
The resulting representation gates the signal transmitted
from receptor branch $b$ to protein $p$:
\begin{equation}
 h_{ibp}^{(0)}=W_r\tanh\!\bigl(
 \widetilde A_{bp}\operatorname{Sigmoid}(z_{ibp})
 \odot r_{ib}\bigr),
 \label{eq:initial-signal}
\end{equation}
where $W_{\rm bg}$ and $W_r$ are learned projections,
and $\widetilde A_{bp}$ is the scaled receptor edge weight.

Starting from the direct neighbors of each receptor, we use
two layers of signed graph attention (SignedGAT) to propagate
signals among proteins and then to downstream TFs.
The message on edge $p\to v$ is
${\mathbf m_{p\to v}=\epsilon_{pv}\alpha_{pv}W_Vh_p}$,
where $\epsilon_{pv}$ is the regulatory sign, $\alpha_{pv}$ is
the attention weight, and $W_V$ projects the sender state $h_p$.
Further details are provided in Appendix~\ref{app:architecture}.

We combine each protein's updated state with its outgoing
TF messages to form a memory token accessible to both
the decoder and the agent.
In parallel, a direct readout integrates receptor and TF
signals into a response shift, with the TF--gene projection
initialized from regulatory annotations~\citep{muller2023collectri,garcia2019dorohea,han2018trrustv2}.
\paragraph{Memory update.}
Each shared memory vector $M_p$ accumulates gradients
from all cells and receptor branches that retrieve it:
\begin{equation}
 \nabla_{M_p}\mathcal L =
 \sum_{(i,b):\,p\in\mathcal S_{ib}}
 \nabla_{z_{ibp}}\mathcal L,
 \label{eq:protein-update}
\end{equation}
where $\mathcal L$ denotes the training objective.
This enables shared signaling programs to be learned
across perturbations and modalities.
The memory bank remains fixed during inference.

\subsection{Experiment Memory}
\label{sec:experiment-memory}

Historical experiments provide empirical evidence of
shared perturbation responses and donor-specific variation.
We introduce \emph{Experiment Memory} to organize and
retrieve experimental responses indexed by donor $d$,
perturbation $s$, and cellular context $c$
(Figure~\ref{fig:overview}b).
For each training experiment $e$ and modality $m$, the response
$\Delta_e^{(m)}=\bar y_e^{(m)}-\bar x_e^{(m)}$
is the difference between the mean profiles of perturbed
and matched control populations.

\paragraph{Evidence retrieval and aggregation.}
Given a query $(d,s,c)$, we exclude records from the
query sample and retrieve training records matching
the perturbation, cellular context, or both.
Records matching both $s$ and $c$ must come from
donors other than $d$.
For each eligible record $e$, we compute a similarity score
\begin{equation}
 \eta_e=S_{\rm ctrl}(X_c,X_{c_e})
       +S_{\rm pert}(s,s_e),
\end{equation}
where $S_{\rm ctrl}$ measures the similarity between
control profiles and $S_{\rm pert}$ captures perturbation
similarity using signaling pathways and protein sequences.

To prevent donors with more observations from dominating
the retrieved evidence, we weight records by similarity
within each donor and aggregate equally across donors.
For a given molecular feature, the candidate response
from group $k$ is
\begin{equation}
 \delta_k=\frac{1}{|\mathcal D_k|}
 \sum_{d'\in\mathcal D_k}
 \sum_{e\in\mathcal E_{kd'}}
 w_{e\mid kd'}\Delta_e,
 \label{eq:donor-read}
\end{equation}
where $\mathcal D_k$ denotes the contributing donors,
$\mathcal E_{kd'}$ their eligible records, and
$w_{e\mid kd'}$ the softmax-normalized similarity scores
within donor $d'$.
Each available group provides a candidate response
for the agent.

\subsection{Multimodal Decoder}
\label{sec:multimodal-decoder}
As illustrated in Figure~\ref{fig:overview}c, the
multimodal decoder takes the feature tokens $H$ of each control cell
across available modalities and the perturbation
token $h_s$ as inputs.

\paragraph{Multimodal Transformer.}
\begingroup\spaceskip=2.5pt plus 2.56pt minus 1.1pt
\postdisplaypenalty=10000
We adopt a multimodal Transformer architecture based on
MMDiT~\citep{esser2024mmdit}, consisting of $L$ stacked
blocks.
Each block performs two attention operations in parallel.
Control--perturbation attention jointly models
interactions among molecular features across modalities
and the perturbation token.
Mechanism cross-attention allows each feature to
selectively access signaling information from
Mechanism Memory \mbox{(Figure~\ref{fig:overview}a)}.
\begin{equation}
\begin{aligned}
 (J,\Delta h_s) &=
 \operatorname{JointAttn}(\tilde H,h_s),\\
 R &= \operatorname{CrossAttn}(\tilde H,K_M,V_M),
\end{aligned}
\end{equation}
\endgroup
where $\tilde H$ denotes the normalized feature tokens
modulated by the cellular context and perturbation.\newline
The keys $K_M$ encode protein and receptor identities,
while the values $V_M$ encode propagated signals.
We update the perturbation token with $\Delta h_s$
and fuse the two feature updates $J$ and $R$ through
a learned projection, followed by a residual
feed-forward network.
\paragraph{Multimodal readout.}
The output head integrates the final Transformer states
with the response shift derived from receptor and TF
signals in Mechanism Memory (Sec.~\ref{sec:mechanism-memory}).

To account for sparse RNA expression, we use a hurdle
head~\citep{finak2015hurdle,bhattacharya2026elucidating}
during pretraining to estimate the detection probability
$p_0$ and the expected expression $\mu_+$ conditional
on detection.
Both quantities are estimated relative to the
control state.

During joint training, we retain this head for Parse10M.
For additional RNA and protein measurements, we add
the response shift to the output of modality-specific
MLPs and rescale the result to obtain the predicted
change $\widehat{\Delta}$.

The initial prediction for each molecular feature is
\begin{equation}
 \mu_0 =
 \begin{cases}
 p_0\mu_+, & \text{hurdle readout},\\
 x+\widehat{\Delta}, & \text{continuous readout},
 \end{cases}
\end{equation}
where $x$ denotes the control measurement. Applying the decoder to individual control cells yields a population of predicted molecular profiles.

\subsection{Memory-Guided Agent}
\label{sec:memory-agent}
\paragraph{Evidence selection and revision.}
For each molecular feature, let $r_k$ denote a candidate
prediction derived from Experiment Memory
(Sec.~\ref{sec:experiment-memory}).
For continuous readouts, $r_k$ takes one of two forms
\begin{equation}
 r_k =
 \begin{cases}
 x+\delta_k, & \text{response change},\\
 \bar y_{\mathrm{match}}, & \text{treated mean}.
 \end{cases}
\end{equation}
For records matching both the perturbation and cellular context,
we compute $\bar y_{\mathrm{match}}$ by applying the weights in
Eq.~\eqref{eq:donor-read} to the observed treated means $\bar y_e$.
For hurdle readouts, we construct $r_k$ from retrieved
changes in detection frequency and positive expression.

The agent scores each candidate using the decoder state,
control measurements, initial prediction, and summary
statistics of the retrieved evidence.
The experimental reference is
${b^{(1)}=\sum_k\pi_k^{(1)}r_k}$,
where $\pi_k^{(1)}$ are softmax weights over eligible candidates.
If no candidate is available or the gate rejects the reference,
the agent retains $\mu_0$ and stops.
Otherwise, a separate head predicts a weight $g^{(1)}\in[0,1]$
for the first revision
\begin{equation}
 \mu_1=\mu_0+g^{(1)}(b^{(1)}-\mu_0).
\end{equation}

\paragraph{Mechanism-guided verification.}
Following the initial revision, the agent ranks
revised features by the normalized discrepancy
between $\mu_1$ and $b^{(1)}$.
For the highest-ranked features, it queries
Mechanism Memory again using feedback from
its first decision.

The new query incorporates the initial revision
weight $g^{(1)}$, the applied change $\mu_1-\mu_0$,
and the remaining discrepancy $b^{(1)}-\mu_1$.
The agent uses the retrieved signals to estimate $g^{(2)}$
and rescore the candidates when several are available.
The updated reference ${b^{(2)}=\sum_k\pi_k^{(2)}r_k}$
yields a \mbox{second proposal}
\begin{equation}
 \mu_2 = \mu_0+g^{(2)}(b^{(2)}-\mu_0).
\label{eq:agent-revision}
\end{equation}
The final prediction is $\mu=\mu_2$ if the learned verifier
accepts the proposal and $\mu=\mu_1$ if verification is
skipped or the proposal is rejected.
Both proposals start from $\mu_0$ to avoid
counting the same experimental evidence twice.
For selected datasets, we further calibrate
population-level predictions using matched
experimental observations
(Appendix~\ref{app:agent-details}).

\subsection{Training Objectives}
\label{sec:training-objectives}

We jointly optimize multi-omics response prediction
and memory-guided decision making:
\begin{equation}
\begin{aligned}
\mathcal L ={}&
\frac{1}{|\mathcal M|}
\sum_{m\in\mathcal M}\mathcal L_m
+\lambda_{\rm joint}\mathcal L_{\rm joint}\\
&+\lambda_{\rm agent}\mathcal L_{\rm decision}
+\mathcal L_{\rm aux}.
\end{aligned}
\label{eq:training-objective}
\end{equation}

\paragraph{Response prediction.}
For each observed modality $m\in\mathcal M$,
$\mathcal L_m$ supervises population mean responses
and, where available, single-cell distributions.
For modalities measured in the same cells,
$\mathcal L_{\rm joint}$ matches their joint distribution
using maximum mean discrepancy (MMD).
The auxiliary loss $\mathcal L_{\rm aux}$ supervises
initial predictions and response differences across
perturbations.

\paragraph{Decision supervision.}
At each decision round, the agent learns whether
a proposed revision reduces prediction error.
For each molecular feature, we define the gain as
\begin{equation}
G =
\frac{(\Delta_{\rm keep}-\Delta)^2
-(\Delta_{\rm revise}-\Delta)^2}
{\tau_{\rm loss}^{2}},
\label{eq:action-gain}
\end{equation}
where $\Delta_{\rm keep}$, $\Delta_{\rm revise}$,
and $\Delta$ denote the current, proposed, and
observed mean responses, respectively,
and $\tau_{\rm loss}$ is the feature scale.
$\mathcal L_{\rm decision}$ supervises the gate
and verifier using weighted binary cross-entropy
with target $\mathbf{1}\{G>0\}$ and additionally
penalizes prediction errors of the proposed revisions.
Appendix~\ref{app:optimization} provides the detailed
loss definitions and weights.

\section{Experiments and Results}
\label{sec:experiment}

\subsection{Experimental Setup}
\begin{figure*}[t]
\centering
\includegraphics[width=\textwidth]{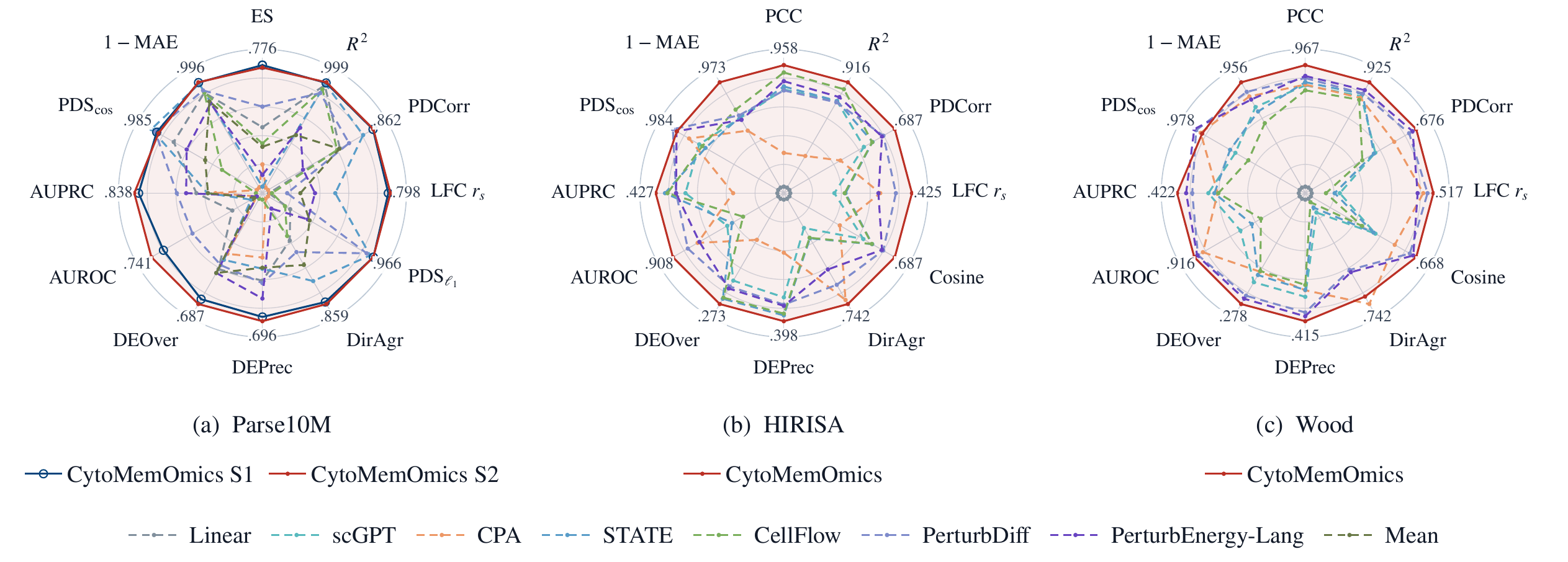}
\caption{Transcriptomic response prediction.
Blue shows CytoMemOmics after Parse10M pretraining (S1) and red after joint training on all seven datasets (S2).
Each axis is scaled independently. We plot $1-\mathrm{MAE}$ so larger radii indicate better performance.
Rim labels give the best score on each axis across all models shown, including S1 in panel~a.}
\label{fig:parse-radar}
\end{figure*}

\paragraph{Datasets.}
We evaluate CytoMemOmics across seven cytokine or signaling perturbation datasets spanning the transcriptome, cell-surface proteome, and secretome.
Our primary dataset is Parse10M~\citep{oesinghaus2025parse10m}, one of the largest publicly available single-cell transcriptome datasets for cytokine perturbations.
We follow STATE~\citep{adduri2026state} for preprocessing and the donor--cytokine split and use the 2,000 highly variable genes released with PerturbDiff~\citep{yuan2026perturbdiff}.

For the transcriptomic modality, we additionally select HIRISA~\citep{moss2025hirisa} and the PBMC stimulation dataset of Wood et al.~\citep{wood2026wood} (hereafter Wood), which both profile several interferons or cytokines across human blood immune subsets, using held-out donors for validation and testing.
For the cell-surface protein modality, we use two paired single-cell RNA--ADT datasets.
The CITE-seq arm of DOGMA~\citep{xu2022dogma} profiles stimulated blood T-cell subsets, and Caron~\citep{caron2026caron} profiles stimulated monocytes and macrophages across four human tissues.
For the secretome modality, we include Chen Blood~\citep{chen2023blood}, which jointly measures RNA, ADT, and single-cell cytokine secretion in stimulated lymphocytes, and nELISA~\citep{dagher2025nelisa}, a large-scale screen that measures secreted proteins in the supernatant of each stimulated PBMC culture well.
We hold out donor--perturbation pairs on Parse10M and Caron and entire donors on the other five datasets (Appendix~\ref{app:datasets}).

\paragraph{Training.}
We train CytoMemOmics in two stages. In Stage 1, we pretrain the model on Parse10M for 6,000 updates to learn shared signaling mechanisms and transcriptional responses. We gradually introduce Experiment Memory and enable the agent to make adaptive revision decisions during training.
In Stage 2, we initialize the shared parameters from Stage 1 and jointly train on all seven datasets for 2,000 updates. Each optimization step samples one dataset and supervises its observed modalities. We select the checkpoint with the lowest average relative MSE across validation datasets.

\begin{table*}[!t]
\centering
\caption{Transcriptomic response prediction.
S1 and S2 denote Parse10M pretraining and joint training. S2 includes population calibration on HIRISA and Wood.
Parse10M baseline scores except PerturbEnergy-Lang come from prior work (Appendix~\ref{app:baselines}). We exclude SCALE from rankings because its protocol differs.
\textbf{Bold} and \underline{underline} mark the best and second-best distinct scores at the displayed precision.}
\label{tab:parse-main}
\footnotesize
\renewcommand{\arraystretch}{0.91}
\setlength{\tabcolsep}{2pt}
\begin{tabular*}{\linewidth}{@{\extracolsep{\fill}}lrrrrrrrrr@{}}
\toprule
Method & PDCorr & LFC $r_s$ & DirAgr & DEPrec & DEOver & AUROC & AUPRC & PDS$_{\cos}$ & RMSE$\downarrow$ \\
\midrule
\multicolumn{10}{l}{\textbf{Parse10M}} \\
Linear & 0.646 & 0.366 & 0.666 & 0.581 & 0.549 & 0.556 & 0.591 & 0.903 & 0.021 \\
Mean & 0.642 & 0.478 & 0.740 & 0.544 & 0.564 & 0.506 & 0.545 & 0.787 & 0.029 \\
CPA & 0.181 & 0.369 & 0.539 & 0.515 & 0.488 & 0.500 & 0.515 & 0.597 & 0.105 \\
STATE & 0.796 & 0.602 & 0.789 & 0.547 & 0.512 & 0.513 & 0.547 & \textbf{0.985} & \underline{0.012} \\
CellFlow & 0.628 & 0.377 & 0.652 & 0.350 & 0.270 & 0.502 & 0.354 & 0.725 & 0.019 \\
PerturbDiff & 0.705 & 0.431 & 0.701 & 0.588 & 0.533 & 0.647 & 0.669 & \underline{0.972} & 0.018 \\
SCALE & 0.643 & 0.227 & 0.679 & 0.528 & 0.443 & -- & -- & -- & -- \\
PerturbEnergy-Lang & 0.407 & 0.530 & 0.569 & 0.632 & 0.564 & 0.500 & 0.632 & 0.855 & 0.027 \\
\cmidrule(lr){1-10}
CytoMemOmics S1 & \underline{0.860} & \underline{0.790} & \underline{0.853} & \underline{0.684} & \underline{0.668} & \underline{0.713} & \underline{0.821} & 0.966 & \textbf{0.011} \\
CytoMemOmics S2 & \textbf{0.862} & \textbf{0.798} & \textbf{0.859} & \textbf{0.696} & \textbf{0.687} & \textbf{0.741} & \textbf{0.838} & 0.959 & \textbf{0.011} \\
\midrule
\multicolumn{10}{l}{\textbf{HIRISA}} \\
Linear & 0.276 & 0.108 & 0.550 & 0.192 & 0.112 & 0.833 & 0.202 & 0.613 & 0.137 \\
scGPT & 0.566 & 0.223 & 0.603 & 0.358 & 0.237 & 0.869 & 0.372 & 0.891 & 0.090 \\
CPA & 0.475 & 0.343 & \underline{0.734} & 0.282 & 0.175 & 0.890 & 0.284 & 0.927 & 0.121 \\
STATE & 0.600 & 0.252 & 0.622 & \underline{0.388} & \underline{0.265} & 0.866 & \underline{0.410} & 0.869 & 0.086 \\
CellFlow & 0.599 & 0.250 & 0.621 & 0.385 & 0.263 & 0.858 & 0.405 & 0.881 & \underline{0.081} \\
PerturbDiff & \underline{0.642} & \underline{0.383} & 0.707 & 0.370 & 0.246 & \underline{0.897} & 0.389 & \textbf{0.984} & 0.095 \\
PerturbEnergy-Lang & 0.637 & 0.338 & 0.679 & 0.372 & 0.249 & 0.889 & 0.389 & \underline{0.971} & 0.093 \\
\cmidrule(lr){1-10}
CytoMemOmics & \textbf{0.687} & \textbf{0.425} & \textbf{0.742} & \textbf{0.398} & \textbf{0.273} & \textbf{0.908} & \textbf{0.427} & 0.970 & \textbf{0.079} \\
\midrule
\multicolumn{10}{l}{\textbf{Wood}} \\
Linear & 0.205 & 0.108 & 0.535 & 0.119 & 0.067 & 0.763 & 0.127 & 0.772 & 0.192 \\
scGPT & 0.493 & 0.202 & 0.562 & 0.355 & 0.234 & 0.849 & 0.346 & 0.897 & 0.105 \\
CPA & 0.578 & 0.483 & \textbf{0.742} & 0.339 & 0.213 & 0.904 & 0.323 & 0.965 & 0.114 \\
STATE & 0.487 & 0.185 & 0.552 & 0.339 & 0.220 & 0.833 & 0.331 & 0.907 & 0.106 \\
CellFlow & 0.435 & 0.156 & 0.542 & 0.326 & 0.212 & 0.819 & 0.322 & 0.872 & 0.113 \\
PerturbDiff & 0.644 & \underline{0.497} & 0.675 & 0.393 & 0.261 & 0.911 & 0.385 & \underline{0.974} & 0.104 \\
PerturbEnergy-Lang & \underline{0.660} & 0.464 & 0.679 & \underline{0.403} & \underline{0.267} & \underline{0.912} & \underline{0.400} & \textbf{0.978} & \underline{0.101} \\
\cmidrule(lr){1-10}
CytoMemOmics & \textbf{0.676} & \textbf{0.517} & \underline{0.727} & \textbf{0.415} & \textbf{0.278} & \textbf{0.916} & \textbf{0.422} & 0.962 & \textbf{0.089} \\
\bottomrule
\end{tabular*}
\end{table*}

\paragraph{Baselines.}
We compare CytoMemOmics with statistical and deep learning approaches for perturbation response prediction. For transcriptomic prediction, we include Mean~\citep{kernfeld2025mean}, Linear~\citep{ahlmann2024linear}, CPA~\citep{lotfollahi2023cpa}, scGPT~\citep{cui2024scgpt}, STATE~\citep{adduri2026state}, CellFlow~\citep{klein2025cellflow}, PerturbDiff~\citep{yuan2026perturbdiff}, SCALE~\citep{chen2026scale}, and PerturbEnergy-Lang~\citep{yan2026perturbenergy}. On HIRISA and Wood, we train each neural baseline separately on the target dataset (Appendix~\ref{app:baselines}).

For multi-omics prediction, we compare against Mean,
Ridge regression, $k$-nearest neighbors ($k$NN),
a multilayer perceptron (MLP), MultiPert~\citep{zhao2026multipert},
and MultiCPA~\citep{inecik2022multicpa} where applicable.

\begin{table*}[t]
\centering
\caption{Multi-omics response prediction. We apply population calibration to CytoMemOmics on DOGMA, Caron and nELISA (Appendix~\ref{app:additional-results}). Chen Blood has two test conditions. We omit correlations for its two secretion channels.
\textbf{Bold} and \underline{underline} mark the best
and second-best distinct scores for each dataset and
modality at the displayed precision.}
\label{tab:native-reference}
\fontsize{8}{9.5}\selectfont
\setlength{\tabcolsep}{1.3pt}
\renewcommand{\arraystretch}{0.96}
\begin{minipage}[t]{0.49\linewidth}
\begin{tabular*}{\linewidth}[t]{@{\extracolsep{\fill}}lr@{\hspace{7pt}}rrrr@{}}
\toprule
Method & MSE$\downarrow$ & MAE$\downarrow$ & PDCorr$\uparrow$ & Spearman$\uparrow$ & DirAgr$\uparrow$ \\
\midrule
\multicolumn{6}{c}{\textbf{DOGMA: RNA}} \\
Mean & 9.98e-3 & 4.60e-2 & 0.480 & 0.328 & 0.617 \\
Ridge & 5.38e-3 & 3.64e-2 & 0.684 & 0.411 & 0.640 \\
$k$NN & 8.11e-3 & 4.19e-2 & 0.561 & 0.333 & 0.602 \\
MLP & \underline{4.86e-3} & \underline{3.53e-2} & \underline{0.730} & 0.418 & 0.639 \\
MultiPert & 1.06e-2 & 4.71e-2 & 0.621 & \underline{0.462} & \underline{0.681} \\
MultiCPA-concat & 5.44e-3 & 3.93e-2 & 0.664 & 0.457 & 0.670 \\
MultiCPA-PoE & 5.69e-3 & 4.04e-2 & 0.647 & 0.436 & 0.664 \\
CytoMemOmics & \textbf{3.18e-3} & \textbf{2.88e-2} & \textbf{0.806} & \textbf{0.563} & \textbf{0.713} \\
\midrule
\multicolumn{6}{c}{\textbf{Caron: RNA}} \\
Mean & 2.33e-2 & 5.54e-2 & 0.393 & 0.279 & 0.595 \\
Ridge & 1.62e-2 & 4.55e-2 & \textbf{0.643} & \textbf{0.439} & \underline{0.651} \\
$k$NN & \textbf{1.40e-2} & \underline{4.44e-2} & 0.597 & \underline{0.419} & 0.630 \\
MLP & 1.64e-2 & 4.95e-2 & 0.619 & 0.407 & 0.633 \\
MultiPert & 2.89e-2 & 6.86e-2 & 0.584 & 0.371 & 0.632 \\
MultiCPA-concat & 2.90e-2 & 7.26e-2 & 0.489 & 0.296 & 0.598 \\
MultiCPA-PoE & 3.00e-2 & 7.39e-2 & 0.489 & 0.294 & 0.598 \\
CytoMemOmics & \underline{1.51e-2} & \textbf{4.41e-2} & \underline{0.639} & 0.417 & \textbf{0.654} \\
\midrule
\multicolumn{6}{c}{\textbf{Chen Blood: RNA}} \\
Mean & 1.44e-3 & 1.32e-2 & 0.845 & \underline{0.510} & 0.681 \\
Ridge & 1.39e-3 & 1.33e-2 & 0.869 & \textbf{0.513} & 0.686 \\
$k$NN & 1.47e-3 & 1.35e-2 & 0.845 & 0.505 & 0.673 \\
MLP & \underline{1.18e-3} & \underline{1.26e-2} & \textbf{0.876} & 0.497 & \textbf{0.711} \\
MultiCPA-concat & 2.30e-3 & 2.21e-2 & 0.739 & 0.301 & 0.628 \\
MultiCPA-PoE & 2.38e-3 & 2.29e-2 & 0.765 & 0.305 & 0.626 \\
CytoMemOmics & \textbf{1.02e-3} & \textbf{1.22e-2} & \underline{0.873} & 0.479 & \underline{0.693} \\
\midrule
\multicolumn{6}{c}{\textbf{Chen Blood: secreted proteins}} \\
Mean & 0.206 & 0.361 & -- & -- & \textbf{1.000} \\
Ridge & 0.202 & 0.341 & -- & -- & \textbf{1.000} \\
$k$NN & 0.211 & 0.328 & -- & -- & \textbf{1.000} \\
MLP & 0.149 & 0.306 & -- & -- & \textbf{1.000} \\
MultiCPA-concat & \textbf{0.102} & \textbf{0.252} & -- & -- & \textbf{1.000} \\
MultiCPA-PoE & 0.249 & 0.357 & -- & -- & \textbf{1.000} \\
CytoMemOmics & \underline{0.120} & \underline{0.303} & -- & -- & \textbf{1.000} \\
\bottomrule

\end{tabular*}

\end{minipage}%
\hfill%
\begin{minipage}[t]{0.49\linewidth}
\begin{tabular*}{\linewidth}[t]{@{\extracolsep{\fill}}lr@{\hspace{7pt}}rrrr@{}}
\toprule
Method & MSE$\downarrow$ & MAE$\downarrow$ & PDCorr$\uparrow$ & Spearman$\uparrow$ & DirAgr$\uparrow$ \\
\midrule
\multicolumn{6}{c}{\textbf{DOGMA: surface proteins}} \\
Mean & 1.71e-2 & 7.49e-2 & 0.400 & 0.125 & 0.569 \\
Ridge & 1.16e-2 & \underline{6.26e-2} & 0.490 & 0.245 & 0.588 \\
$k$NN & 1.60e-2 & 6.94e-2 & 0.432 & 0.196 & 0.559 \\
MLP & \underline{1.14e-2} & \underline{6.26e-2} & 0.525 & 0.273 & 0.592 \\
MultiPert & 6.77e-2 & 0.137 & 0.269 & 0.241 & 0.617 \\
MultiCPA-concat & 1.91e-2 & 8.27e-2 & \underline{0.574} & 0.392 & 0.609 \\
MultiCPA-PoE & 1.69e-2 & 7.49e-2 & 0.570 & \textbf{0.441} & \textbf{0.648} \\
CytoMemOmics & \textbf{7.07e-3} & \textbf{4.93e-2} & \textbf{0.645} & \underline{0.401} & \underline{0.639} \\
\midrule
\multicolumn{6}{c}{\textbf{Caron: surface proteins}} \\
Mean & 4.81e-3 & 3.35e-2 & 0.497 & 0.321 & 0.606 \\
Ridge & \underline{3.61e-3} & \underline{2.98e-2} & \underline{0.624} & \underline{0.429} & \textbf{0.648} \\
$k$NN & 3.77e-3 & 3.08e-2 & 0.579 & \textbf{0.437} & \underline{0.624} \\
MLP & 4.57e-3 & 3.52e-2 & 0.539 & 0.373 & 0.621 \\
MultiPert & 3.41e-2 & 0.141 & 0.412 & 0.296 & 0.583 \\
MultiCPA-concat & 3.54e-2 & 0.142 & 0.308 & 0.231 & 0.568 \\
MultiCPA-PoE & 3.94e-2 & 0.149 & 0.306 & 0.244 & 0.583 \\
CytoMemOmics & \textbf{3.51e-3} & \textbf{2.91e-2} & \textbf{0.643} & 0.404 & 0.609 \\
\midrule
\multicolumn{6}{c}{\textbf{Chen Blood: surface proteins}} \\
Mean & 3.85e-2 & 0.130 & 0.952 & 0.917 & \textbf{0.973} \\
Ridge & 1.83e-2 & 9.07e-2 & 0.958 & 0.928 & \underline{0.959} \\
$k$NN & 2.92e-2 & 0.111 & 0.950 & 0.924 & \textbf{0.973} \\
MLP & \underline{1.51e-2} & \underline{8.14e-2} & \underline{0.961} & \underline{0.931} & \underline{0.959} \\
MultiCPA-concat & 4.76e-2 & 0.131 & 0.892 & 0.811 & 0.878 \\
MultiCPA-PoE & 4.65e-2 & 0.142 & 0.905 & 0.802 & 0.878 \\
CytoMemOmics & \textbf{1.42e-2} & \textbf{7.95e-2} & \textbf{0.965} & \textbf{0.934} & \underline{0.959} \\
\midrule
\multicolumn{6}{c}{\textbf{nELISA: secreted proteins}} \\
Mean & 2.28e-3 & 2.46e-2 & 0.033 & 0.009 & 0.504 \\
Ridge & 1.50e-3 & 2.31e-2 & 0.272 & 0.150 & 0.542 \\
$k$NN & \underline{1.30e-3} & 2.30e-2 & \underline{0.302} & \underline{0.164} & 0.547 \\
MLP & 1.37e-3 & \underline{2.27e-2} & 0.274 & \underline{0.164} & \underline{0.550} \\
CytoMemOmics & \textbf{1.27e-3} & \textbf{2.21e-2} & \textbf{0.336} & \textbf{0.205} & \textbf{0.563} \\
\bottomrule
\end{tabular*}
\end{minipage}%
\end{table*}

\paragraph{Evaluation Metrics.}
We follow the evaluation criteria of Cell-Eval~\citep{adduri2026state} and PerturbDiff~\citep{yuan2026perturbdiff}.
\textbf{(1) Prediction accuracy.} We report root mean squared error (RMSE) for expression profiles and Pearson delta correlation (PDCorr) for changes relative to control means.
\textbf{(2) Differential expression.} We assess recovery of differentially expressed genes using precision (DEPrec), overlap (DEOver), AUROC and AUPRC. We also report directional agreement (DirAgr) and Spearman correlation of log fold changes (LFC $r_s$).
\textbf{(3) Perturbation discrimination.} The perturbation discrimination score (PDS) ranks the correct observed response among all groups by distance to the predicted response. We report $\mathrm{PDS}_{\cos}$, with higher scores indicating better discrimination.

For multi-omics prediction, we compute MSE, MAE, PDCorr, Spearman correlation and DirAgr across measured features and average scores equally across test conditions or wells.
Appendices~\ref{app:metrics} and~\ref{app:parse-results} detail the metrics and grouping protocols.

\begin{figure*}[t]
\centering
\includegraphics[width=\textwidth]{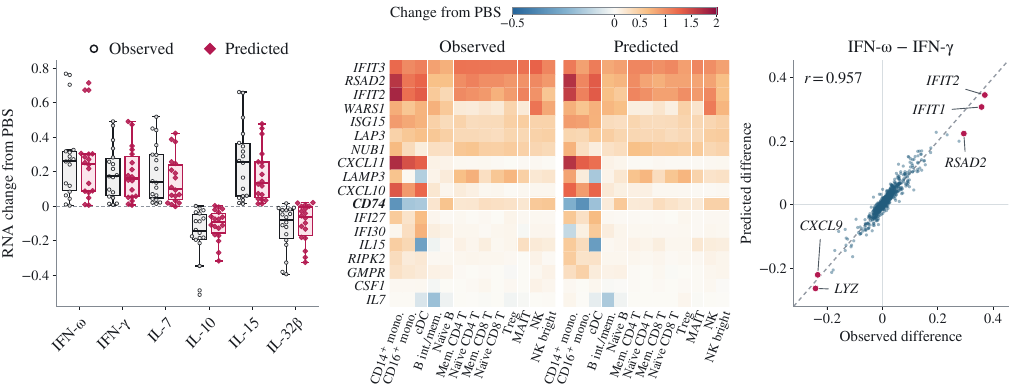}\par
{\small
\makebox[.322\linewidth]{\textit{(a)}~Response distributions}%
\makebox[.405\linewidth]{\textit{(b)}~IFN-$\omega$ responses by cell type}%
\makebox[.273\linewidth]{\textit{(c)}~IFN-$\omega$ versus IFN-$\gamma$}\par}
\caption{\textbf{Interferon responses in Parse10M.}
\textbf{(a)}~Expression changes of 18 Hallmark
interferon-$\alpha$ response genes under six
perturbations relative to pooled PBS controls.
\textbf{(b)}~Responses of the same 18 genes across
13 cell types following IFN-$\omega$ stimulation.
\textbf{(c)}~Observed versus predicted expression
differences between IFN-$\omega$ and IFN-$\gamma$
across 2,000 genes. The dashed line indicates
perfect agreement.}
\label{fig:biological-cases}
\end{figure*}

\subsection{Main Results}

\paragraph{Transcriptomic response prediction.}
CytoMemOmics S2 outperforms all baselines shown in
Figure~\ref{fig:parse-radar} on 11 of 12 metrics for both
Parse10M and HIRISA, and 10
of 12 for Wood.
Across all three datasets, CytoMemOmics achieves the
highest PDCorr and LFC $r_s$ and the lowest RMSE
(Table~\ref{tab:parse-main}),
demonstrating its ability to predict both the magnitude
and relative ranking of transcriptional responses.
On Parse10M, CytoMemOmics improves PDCorr from 0.796
to 0.862 and LFC $r_s$ from 0.602 to 0.798 over STATE.
It also consistently outperforms all baselines in
identifying differentially expressed genes, achieving
the highest DEPrec, DEOver, AUROC, and AUPRC across
all three datasets.
These gains extend to held-out donor--cytokine pairs on Parse10M and unseen donors on HIRISA and Wood.

On Parse10M, joint multi-omics training further
improves AUPRC from 0.821 to 0.838 over Stage~1,
with gains for 60 of 62 cytokines.
With the same number of additional updates, joint training
also achieves higher scores on all four measures of
differential expression recovery than continued pretraining
on Parse10M alone (Appendix~\ref{app:training-controls},
Table~\ref{tab:parse-training}).

\begin{table*}[!t]
\centering
\caption{Memory ablations of CytoMemOmics across datasets. We report $10^3\times\mathrm{MSE}$ on matched test conditions. Bold marks the lowest MSE in each column.}
\label{tab:readout-reference}
\small
\setlength{\tabcolsep}{1.25pt}
\renewcommand{\arraystretch}{1.08}
\begin{tabular*}{\linewidth}{@{\extracolsep{\fill}}lrrrrrrrr@{}}
\toprule
 & Parse10M & HIRISA & Wood & \multicolumn{2}{c}{DOGMA} & \multicolumn{2}{c}{Caron} & nELISA \\
\cmidrule(lr){5-6}\cmidrule(lr){7-8}
Setting & RNA & RNA & RNA & RNA & ADT & RNA & ADT & Secreted \\
\midrule
Full model & \textbf{2.937} & \textbf{11.127} & \textbf{13.584} & \textbf{4.136} & \textbf{8.477} & \textbf{15.066} & \textbf{3.509} & \textbf{1.287} \\
w/o mechanism attention & 2.948 & 14.215 & 14.472 & 7.820 & 10.182 & 16.943 & 4.044 & 1.324 \\
w/o \textit{Mechanism Memory} & 3.081 & 14.548 & 14.647 & 8.459 & 13.037 & 17.754 & 4.604 & 1.347 \\
w/o \textit{Experiment Memory} & 3.576 & 21.146 & 17.940 & 11.485 & 11.871 & 21.548 & 5.272 & 1.816 \\
w/o both memories & 4.431 & 22.152 & 18.533 & 12.837 & 19.031 & 23.947 & 6.682 & 2.088 \\
\bottomrule
\end{tabular*}
\end{table*}

\paragraph{Multi-omics response prediction.}
CytoMemOmics consistently improves the prediction
of cell-surface protein responses
(Table~\ref{tab:native-reference}).
Across DOGMA, Caron, and Chen Blood, it achieves
the lowest MSE and MAE and the highest PDCorr.
On DOGMA, CytoMemOmics reduces the MSE of
cell-surface protein prediction by approximately 38\% 
relative to the strongest baseline.
For secreted proteins, CytoMemOmics outperforms
all evaluated baselines across five metrics on nELISA.
On DOGMA, where we train on one donor and test on the other, CytoMemOmics leads on all five RNA metrics. It also achieves the lowest RNA MSE and MAE on Chen Blood.

\subsection{Ablation Studies}
\begin{table*}[!t]
\centering
\caption{Agent ablations of CytoMemOmics across datasets. We report $10^3\times\mathrm{MSE}$ on matched test conditions. A fixed gate applies a single revision with weight $g$. Removing the controller also assigns equal weights to all eligible sources.}
\label{tab:agent-ablations}
\small
\setlength{\tabcolsep}{1.25pt}
\renewcommand{\arraystretch}{1.08}
\begin{tabular*}{\linewidth}{@{\extracolsep{\fill}}lrrrrrrr@{}}
\toprule
 & HIRISA & Wood & \multicolumn{2}{c}{DOGMA} & \multicolumn{2}{c}{Caron} & nELISA \\
\cmidrule(lr){4-5}\cmidrule(lr){6-7}
Setting & RNA & RNA & RNA & ADT & RNA & ADT & Secreted \\
\midrule
Full agent & \textbf{11.127} & \textbf{13.584} & \textbf{4.136} & 8.477 & \textbf{15.066} & \textbf{3.509} & \textbf{1.287} \\
w/o learned source weights & 12.825 & 15.908 & 4.703 & 8.537 & 16.786 & 4.047 & 1.443 \\
w/o adaptive gate ($g=0.5$) & 13.710 & 14.757 & 5.672 & \textbf{8.361} & 15.820 & 3.985 & 1.422 \\
w/o controller ($g=0.5$) & 15.251 & 16.592 & 6.663 & 9.421 & 17.804 & 4.418 & 1.547 \\
w/o controller ($g=1$) & 11.665 & 16.305 & 5.319 & 11.257 & 18.008 & 4.255 & 1.388 \\
\bottomrule
\end{tabular*}
\end{table*}

We disable each component at inference before population calibration, using the same test conditions and control draws for all variants (Appendix~\ref{app:ablation-protocol}).

\paragraph{Memory contributions.}
Removing either memory increases MSE on all eight tasks in Table~\ref{tab:readout-reference}. Removing both gives the largest increase on every task.
These results suggest that biological mechanisms and
historical experimental observations provide complementary
information for perturbation prediction.

Experiment Memory contributes more to all five RNA
prediction tasks.
Mechanism Memory contributes more to
surface protein prediction on DOGMA, despite both
modalities being measured in the same cells.
This finding suggests that different molecular modalities
may rely on the two memories to different extents.
Blocking the decoder and agent from attending to signaling tokens increases RNA MSE by up to 89.1\%, even with the direct response shift retained.

\paragraph{Agent decisions.}
The full agent yields lower MSE than both variants without the controller on all seven tasks
(Table~\ref{tab:agent-ablations}).
Assigning uniform weights to experimental sources
increases MSE across all tasks, with the largest
increase of 17.1\% on Wood.
Adaptive revision further improves prediction accuracy
on six of the seven tasks compared with a fixed update.
The slight decline in surface protein prediction on
DOGMA may reflect the limited experimental records
available for assessing evidence reliability.
These results highlight the importance of learning
both which experimental evidence to prioritize and
how much to revise each molecular prediction.

\begin{figure}[t]
\centering
\includegraphics[width=\columnwidth]{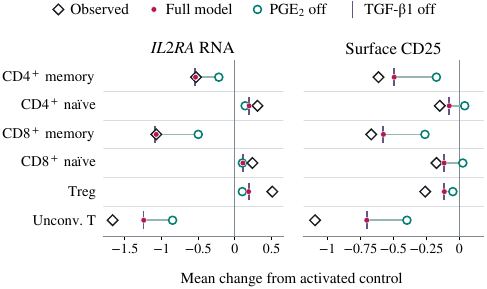}
\caption{\textbf{Cross-modal responses in DOGMA.}
Changes in \textit{IL2RA} RNA and surface CD25
abundance relative to activated controls under
combined PGE$_2$ and TGF-$\beta$1 stimulation.
Open circles and vertical ticks indicate predictions
after masking the PGE$_2$ and TGF-$\beta$1 signaling
branches, respectively, with both inputs retained.}
\label{fig:il2ra}
\end{figure}

\subsection{Biological Interpretability}
\label{sec:biological-interpretability}

\paragraph{Context and perturbation specificity.}
We examined whether CytoMemOmics captures coordinated
transcriptional responses using 18 genes from the
Hallmark interferon-$\alpha$ response gene
set~\citep{liberzon2015hallmark}.
The model captures their coordinated upregulation
under IFN-$\omega$, IFN-$\gamma$, IL-7, and IL-15,
as well as their predominant downregulation under
IL-10 and IL-32$\beta$
(Figure~\ref{fig:biological-cases}a).

Under the same IFN-$\omega$ stimulation, immune
cell types exhibited distinct responses in both
direction and magnitude.
CytoMemOmics correctly predicts the upregulation
of \textit{CD74} in lymphocytes and its downregulation
in monocytes and conventional dendritic cells
(Figure~\ref{fig:biological-cases}b).
After centering each gene across cell types,
predicted and observed responses remain strongly
correlated ($r=0.969$), indicating that the model
captures context-dependent transcriptional responses.

Although IFN-$\omega$ and IFN-$\gamma$ induce
similar transcriptional programs, their effects
on individual genes differ.
CytoMemOmics correctly predicts the stronger induction
of \textit{IFIT2} by IFN-$\omega$ and of
\textit{CXCL9} by IFN-$\gamma$.
Predicted and observed expression differences
are strongly correlated across genes
($r=0.957$, Figure~\ref{fig:biological-cases}c).

\paragraph{Shared signaling across modalities.}
We further investigated how CytoMemOmics uses
shared signaling mechanisms across modalities
in DOGMA.
Under combined PGE$_2$ and TGF-$\beta$1 stimulation,
surface CD25 abundance decreased in all six T-cell
subsets, whereas expression of its encoding gene
\textit{IL2RA} increased in three.
CytoMemOmics correctly predicts both response
directions in every subset (Figure~\ref{fig:il2ra}).

Masking the PGE$_2$ branch in \emph{Mechanism Memory}
approximately doubled RMSE in both modalities
and reversed the predicted CD25 response in
na\"ive CD4$^+$ and CD8$^+$ T cells.
Masking the TGF-$\beta$1 branch changed both errors
by less than 1\%.
These findings illustrate how the model leverages
a shared signaling branch while preserving
modality-specific responses, including opposing
changes in gene expression and surface protein
abundance.

\section{Conclusion}
\label{sec:conclusion}

We proposed CytoMemOmics, a virtual cell agent for
predicting cytokine responses across the transcriptome,
surface proteome, and secretome.
The agent uses \emph{Mechanism Memory} to adapt shared
signaling programs to the cellular context.
It draws on \emph{Experiment Memory} to decide which
predictions to revise and by how much.

In evaluations on seven datasets, CytoMemOmics captured
how cytokine responses vary across cell types and modalities.
Ablations showed that the two memories can contribute
differently to RNA and surface protein predictions,
even when both modalities are measured in the same cells.
We plan to extend the agent to learn continually from new
experiments and predict how responses evolve over time.

\ifdefined\ispreprint
  \section*{Acknowledgements}

This work was supported by the AI for Science
(AI4S)-Preferred Program, Peking University Shenzhen Graduate School, Shenzhen, China (6120500718),
the National Key Research and Development Program
of China (2024YFA0917600), and the Guangdong
Provincial Key Laboratory of AI for Science
(2026B12120100033).
\fi

\section*{AI Disclosure Statement}
Generative AI was used to assist in outlining, drafting, and language refinement for this work. All final arguments, analysis, factual verification, and editorial decisions remain solely the responsibility of the authors.

\section*{Impact Statement}
This paper presents work whose goal is to advance the field of machine learning. There are many potential societal consequences of our work, none of which we feel must be specifically highlighted here.

\FloatBarrier
\bibliographystyle{icml2027/icml2027}
\bibliography{references}

@article{adduri2026state,
  title={Predicting cellular responses to perturbation across diverse contexts with {State}},
  author={Adduri, Abhinav K and Gautam, Dhruv and Bevilacqua, Beatrice and Naghipourfar, Mohsen and Imran, Alishba and Shah, Rohan and Teyssier, Noam and Verma, Rishi and Carpenter, Christopher and Eraslan, Basak and others},
  journal={Cell},
  volume={189},
  number={19},
  pages={5914--5931.e20},
  year={2026},
  publisher={Elsevier}
}

@article{yuan2026perturbdiff,
  title={{PerturbDiff}: Functional diffusion for single-cell perturbation modeling},
  author={Yuan, Xinyu and Liu, Xixian and Zhang, Ya Shi and Zhang, Zuobai and Guo, Hongyu and Tang, Jian},
  journal={arXiv preprint arXiv:2602.19685},
  year={2026}
}

@article{klein2025cellflow,
  title={{CellFlow} enables generative single-cell phenotype modeling with flow matching},
  author={Klein, Dominik and Fleck, Jonas Simon and Bobrovskiy, Daniil and Zimmermann, Lea and Becker, S{\"o}ren and Palma, Alessandro and Dony, Leander and Tejada-Lapuerta, Alejandro and Huguet, Guillaume and Lin, Hsiu-Chuan and others},
  journal={bioRxiv},
  doi={10.1101/2025.04.11.648220},
  year={2025},
  publisher={Cold Spring Harbor Laboratory}
}

@article{zhao2026multipert,
  title={{MultiPert}: An adversarial alignment and dual attention framework for single-cell multi-omics perturbation prediction},
  author={Zhao, Mengyuan and Tang, Xinyue and Li, Jiawei and Liang, Cheng and Tang, Jijun and Guo, Fei},
  journal={PLOS Computational Biology},
  volume={22},
  number={3},
  pages={e1014054},
  year={2026},
  publisher={Public Library of Science, San Francisco, CA USA}
}

@article{zhang2026lingshu,
  title={{Lingshu-Cell}: A generative cellular world model for transcriptome modeling toward virtual cells},
  author={Zhang, Han and Yuan, Guo-Hua and Yuan, Chaohao and Xu, Tingyang and Bian, Tian and Cheng, Hong and Huang, Wenbing and Zhao, Deli and Rong, Yu},
  journal={arXiv preprint arXiv:2603.25240},
  year={2026}
}

@article{song2026scanyomics,
  title={{scAnyOmics}: Foundation-Model Distillation for Any-to-Any Completion of Multi-omics Virtual Cells},
  author={Song, Zhaoqi and Du, Ye and Iwasawa, Yusuke and Matsuo, Yutaka and Niu, Qian},
  journal={arXiv preprint arXiv:2610.41399},
  year={2026}
}

@article{lotfollahi2019scgen,
  title={{scGen} predicts single-cell perturbation responses},
  author={Lotfollahi, Mohammad and Wolf, F Alexander and Theis, Fabian J},
  journal={Nature Methods},
  volume={16},
  number={8},
  pages={715--721},
  year={2019},
  publisher={Nature Publishing Group US, New York}
}

@article{lotfollahi2023cpa,
  title={Predicting cellular responses to complex perturbations in high-throughput screens},
  author={Lotfollahi, Mohammad and Klimovskaia Susmelj, Anna and De Donno, Carlo and Hetzel, Leon and Ji, Yuge and Ibarra, Ignacio L and Srivatsan, Sanjay R and Naghipourfar, Mohsen and Daza, Riza M and Martin, Beth and others},
  journal={Molecular Systems Biology},
  volume={19},
  number={6},
  pages={e11517},
  year={2023},
  publisher={Springer}
}

@article{cui2024scgpt,
  title={{scGPT}: toward building a foundation model for single-cell multi-omics using generative {AI}},
  author={Cui, Haotian and Wang, Chloe and Maan, Hassaan and Pang, Kuan and Luo, Fengning and Duan, Nan and Wang, Bo},
  journal={Nature Methods},
  volume={21},
  number={8},
  pages={1470--1480},
  year={2024},
  publisher={Nature Publishing Group US, New York}
}

@article{bunne2023cellot,
  title={Learning single-cell perturbation responses using neural optimal transport},
  author={Bunne, Charlotte and Stark, Stefan G and Gut, Gabriele and Del Castillo, Jacobo Sarabia and Levesque, Mitch and Lehmann, Kjong-Van and Pelkmans, Lucas and Krause, Andreas and R{\"a}tsch, Gunnar},
  journal={Nature Methods},
  volume={20},
  number={11},
  pages={1759--1768},
  year={2023},
  publisher={Nature Publishing Group US, New York}
}

@article{roohani2024gears,
  title={Predicting transcriptional outcomes of novel multigene perturbations with {GEARS}},
  author={Roohani, Yusuf and Huang, Kexin and Leskovec, Jure},
  journal={Nature Biotechnology},
  volume={42},
  number={6},
  pages={927--935},
  year={2024},
  publisher={Nature Publishing Group US, New York}
}

@article{wenkel2026txpert,
  title={{TxPert}: using multiple knowledge graphs for prediction of transcriptomic perturbation effects},
  author={Wenkel, Frederik and Tu, Wilson and Masschelein, Cassandra and Shirzad, Hamed and Hodgson, Liam and Bendidi, Ihab and Eastwood, Cian and Whitfield, Shawn T and Russell, Craig and El Mesbahi, Yassir and others},
  journal={Nature Biotechnology},
  doi={10.1038/s41587-026-03113-4},
  year={2026},
  publisher={Nature Publishing Group US, New York}
}

@article{jiang2026dspin,
  title={{D-SPIN} constructs regulatory network models from {scRNA-seq} that reveal organizing principles of perturbation response},
  author={Jiang, Jialong and Chen, Sisi and Tsou, Tiffany and McGinnis, Christopher S and Khazaei, Tahmineh and Zhu, Qin and Park, Jong H and Strazhnik, Inna-Marie and Vielmetter, Jost and Gong, Yingying and others},
  journal={Cell},
  volume={189},
  number={13},
  pages={4159--4184.e35},
  year={2026},
  publisher={Elsevier}
}

@article{skok2026glmprior,
  title={{GLM-Prior}: a genomic language model for transferable sequence-derived priors in gene regulatory network inference},
  author={Skok Gibbs, Claudia and Chen, Angelica and Bonneau, Richard and Cho, Kyunghyun},
  journal={Nature Communications},
  volume={17},
  number={1},
  pages={10225},
  year={2026},
  publisher={Nature Publishing Group UK, London}
}

@article{baghdassarian2026sclembas,
  title={{scLEMBAS}: Context-Aware Modeling of Signaling Pathway Activity at Single-Cell Resolution},
  author={Baghdassarian, Hratch M and Meimetis, Nikolaos and Nordenstorm, Olof and Joughin, Brian A and Nilsson, Avlant and Lauffenburger, Douglas A},
  journal={bioRxiv},
  doi={10.64898/2026.07.20.739670},
  year={2026},
  publisher={Cold Spring Harbor Laboratory}
}

@article{nilsson2022lembas,
  title={Artificial neural networks enable genome-scale simulations of intracellular signaling},
  author={Nilsson, Avlant and Peters, Joshua M and Meimetis, Nikolaos and Bryson, Bryan and Lauffenburger, Douglas A},
  journal={Nature Communications},
  volume={13},
  number={1},
  pages={3069},
  year={2022},
  publisher={Nature Publishing Group UK, London}
}

@article{liu2025gmt,
  title={Beyond Prefixes: {Graph-as-Memory} Cross-Attention for Knowledge Graph Completion with Large Language Models},
  author={Liu, Ruitong and Lin, Boxu and Li, Peize and Li, Siyuan and Wu, Yunjia and Sun, Te and Wu, Chaohan},
  journal={arXiv preprint arXiv:2510.08966},
  year={2025}
}

@article{bi2026biomeme,
  title={{BioMeme}: biological response memory for virtual cells},
  author={Bi, Jia and Zhu, Chenyang and Liu, Haochen and Wang, Yufei and Liu, Ting and Bao, Xinqi and Hu, Runshan and Thiyagalingam, Jeyan and Gunn, Steve R},
  journal={bioRxiv},
  doi={10.64898/2026.11.07.765043},
  year={2026},
  publisher={Cold Spring Harbor Laboratory}
}

@inproceedings{di2026ptrag,
  title={Differentiable Retrieval-Augmented Generation for Predicting Cellular Responses to Gene Perturbation},
  author={Di Francesco, Andrea Giuseppe and Rubbi, Andrea and Jain, Rishabh and Li{\`o}, Pietro},
  booktitle={The Fortieth Annual Conference on Neural Information Processing Systems},
  year={2026}
}

@article{sumers2023coala,
  title={Cognitive architectures for language agents},
  author={Sumers, Theodore R and Yao, Shunyu and Narasimhan, Karthik and Griffiths, Thomas L},
  journal={arXiv preprint arXiv:2309.02427},
  year={2023}
}

@inproceedings{xu2025amem,
  title={{A-Mem}: Agentic Memory for {LLM} Agents},
  author={Xu, Wujiang and Liang, Zujie and Mei, Kai and Gao, Hang and Tan, Juntao and Zhang, Yongfeng},
  booktitle={Advances in Neural Information Processing Systems},
  volume={38},
  pages={17577--17604},
  publisher={Curran Associates, Inc.},
  doi={10.52202/085713-0593},
  year={2025}
}

@article{brilli2026zo1,
  title={Retrieval, not pretraining: {Zo-1} sets the state of the art in single-cell perturbation prediction},
  author={Brilli, Danai and Georgila, Maria},
  journal={arXiv preprint arXiv:2612.04139},
  year={2026}
}

@article{oesinghaus2025parse10m,
  title={A single-cell cytokine dictionary of human peripheral blood},
  author={Oesinghaus, Lukas and Becker, S{\"o}ren and Vornholz, Larsen and Papalexi, Efthymia and Pangallo, Joey and Moinfar, Amir Ali and Liu, Jenni and La Fleur, Alyssa and Shulman, Maiia and Marrujo, Simone and others},
  journal={bioRxiv},
  doi={10.64898/2025.12.12.693897},
  year={2025}
}

@article{dagher2025nelisa,
  title={{nELISA}: a high-throughput, high-plex platform enables quantitative profiling of the inflammatory secretome},
  author={Dagher, Milad and Ongo, Grant and Robichaud, Nathaniel and Kong, Jinglin and Rho, Woojong and Teahulos, Ivan and Tavakoli, Arya and Bovaird, Samantha and Merjaneh, Shahem and Tan, Andrew and others},
  journal={Nature Methods},
  volume={22},
  number={11},
  pages={2375--2385},
  year={2025},
  publisher={Nature Publishing Group US, New York}
}

@article{moss2025hirisa,
  title={Dissecting type {I} and {II} interferon impacts on human immune cells in disease by a cell type-specific interferon response atlas},
  author={Moss, Nicholas and Sakai, Catalina and Kaul, Saransh N and Graybuck, Lucas T and Rachid Zaim, Samir and Angus-Hill, Melinda L and He, Yudong D and Layton, Erik D and Bouvatte, Paige and Wittig, Peter J and others},
  journal={bioRxiv},
  doi={10.64898/2025.12.02.691676},
  year={2025},
  publisher={Cold Spring Harbor Laboratory}
}

@article{wood2026wood,
  title={A map of intra- and intercellular immune responses across diverse in vitro stimuli and inflammatory disease},
  author={Wood, Oliver and Braithwaite, Adam T and Fisher, Josephine and Li, Li and Murray, Lynne and Paluch, Christopher and Jackson-Wood, Matthew A},
  journal={Genome Medicine},
  volume={18},
  pages={148},
  year={2026},
  publisher={Springer}
}

@article{caron2026caron,
  title={Tissue signatures of human macrophages during homeostasis and activation},
  author={Caron, Daniel P and Specht, William L and Nargund, Siddhi and Chen, David and Wells, Steven B and Hwu, Jennifer and Szabo, Peter A and Sims, Peter A and Farber, Donna L},
  journal={The Journal of Immunology},
  volume={215},
  number={3},
  pages={vkaf317},
  year={2026},
  publisher={Oxford University Press}
}

@article{xu2022dogma,
  title={Comprehensive benchmarking of {CITE-seq} versus {DOGMA-seq} single cell multimodal omics},
  author={Xu, Zhongli and Heidrich-O'Hare, Elisa and Chen, Wei and Duerr, Richard H},
  journal={Genome Biology},
  volume={23},
  number={1},
  pages={135},
  year={2022},
  publisher={Springer}
}

@inproceedings{esser2024mmdit,
  title={Scaling rectified flow transformers for high-resolution image synthesis},
  author={Esser, Patrick and Kulal, Sumith and Blattmann, Andreas and Entezari, Rahim and M{\"u}ller, Jonas and Saini, Harry and Levi, Yam and Lorenz, Dominik and Sauer, Axel and Boesel, Frederic and others},
  booktitle={Proceedings of the 41st International Conference on Machine Learning},
  series={Proceedings of Machine Learning Research},
  volume={235},
  pages={12606--12633},
  publisher={PMLR},
  year={2024}
}

@article{turei2021omnipath,
  title={Integrated intra- and intercellular signaling knowledge for multicellular omics analysis},
  author={T{\"u}rei, D{\'e}nes and Valdeolivas, Alberto and Gul, Lejla and Palacio-Escat, Nicol{\`a}s and Klein, Michal and Ivanova, Olga and {\"O}lbei, M{\'a}rton and G{\'a}bor, Attila and Theis, Fabian and M{\'o}dos, Dezs{\H{o}} and others},
  journal={Molecular Systems Biology},
  volume={17},
  number={3},
  pages={e9923},
  year={2021},
  publisher={Springer}
}

@article{muller2023collectri,
  title={Expanding the coverage of regulons from high-confidence prior knowledge for accurate estimation of transcription factor activities},
  author={M{\"u}ller-Dott, Sophia and Tsirvouli, Eirini and Vazquez, Miguel and Ramirez Flores, Ricardo O and {Badia-i-Mompel}, Pau and Fallegger, Robin and T{\"u}rei, D{\'e}nes and L{\ae}greid, Astrid and Saez-Rodriguez, Julio},
  journal={Nucleic Acids Research},
  volume={51},
  number={20},
  pages={10934--10949},
  year={2023},
  publisher={Oxford University Press}
}

@article{garcia2019dorohea,
  title={Benchmark and integration of resources for the estimation of human transcription factor activities},
  author={Garcia-Alonso, Luz and Holland, Christian H and Ibrahim, Mahmoud M and Turei, Denes and Saez-Rodriguez, Julio},
  journal={Genome Research},
  volume={29},
  number={8},
  pages={1363--1375},
  year={2019},
  publisher={Cold Spring Harbor Laboratory Press}
}

@article{han2018trrustv2,
  title={{TRRUST} v2: an expanded reference database of human and mouse transcriptional regulatory interactions},
  author={Han, Heonjong and Cho, Jae-Won and Lee, Sangyoung and Yun, Ayoung and Kim, Hyojin and Bae, Dasom and Yang, Sunmo and Kim, Chan Yeong and Lee, Muyoung and Kim, Eunbeen and others},
  journal={Nucleic Acids Research},
  volume={46},
  number={D1},
  pages={D380--D386},
  year={2018},
  publisher={Oxford University Press}
}

@article{candido2026esmc,
  title={Language modeling materializes a world model of protein biology},
  author={Candido, Salvatore and Hayes, Thomas and Derry, Alexander and Rao, Roshan and Lin, Zeming and Verkuil, Robert and Wu, Bryan Z and Lee, Jin Sub and Bruguera, Elise S and Keval, Jehan A and others},
  journal={bioRxiv},
  doi={10.64898/2026.06.03.729735},
  year={2026},
  publisher={Cold Spring Harbor Laboratory}
}

@article{finak2015hurdle,
  title={{MAST}: a flexible statistical framework for assessing transcriptional changes and characterizing heterogeneity in single-cell {RNA} sequencing data},
  author={Finak, Greg and McDavid, Andrew and Yajima, Masanao and Deng, Jingyuan and Gersuk, Vivian and Shalek, Alex K and Slichter, Chloe K and Miller, Hannah W and McElrath, M Juliana and Prlic, Martin and others},
  journal={Genome Biology},
  volume={16},
  number={1},
  pages={278},
  year={2015},
  publisher={Springer}
}

@inproceedings{miller2016key,
  title={Key-value memory networks for directly reading documents},
  author={Miller, Alexander and Fisch, Adam and Dodge, Jesse and Karimi, Amir-Hossein and Bordes, Antoine and Weston, Jason},
  booktitle={Proceedings of the 2016 Conference on Empirical Methods in Natural Language Processing},
  pages={1400--1409},
  year={2016}
}

@article{bhattacharya2026elucidating,
  title={Elucidating the Design Space of Generative Models for Single-Cell Perturbation Prediction},
  author={Bhattacharya, Sanjukta and Gensbigler, Christian and Karim, Shaamil and Lees, Jon},
  journal={bioRxiv},
  doi={10.64898/2026.06.15.732063},
  year={2026},
  publisher={Cold Spring Harbor Laboratory}
}

@article{hetzel2022chemcpa,
  title={Predicting cellular responses to novel drug perturbations at a single-cell resolution},
  author={Hetzel, Leon and Boehm, Simon and Kilbertus, Niki and G{\"u}nnemann, Stephan and Lotfollahi, Mohammad and Theis, Fabian J},
  journal={Advances in Neural Information Processing Systems},
  volume={35},
  pages={26711--26722},
  year={2022}
}

@article{yan2026perturbenergy,
  author={Yan, Yuchen and Bian, Yatao},
  title={Learning Perturbation-Specific Representations through Conditional Energy Prior for Cellular Response Prediction},
  year={2026},
  journal={arXiv preprint arXiv:2610.18456}
}

@article{chen2026scale,
  author={Chen, Shuizhou and Yu, Lang and Lin, Xueqin and Mao, Xinjie and Zhang, Songming and Gu, Xinyu and Wu, Hao and Xu, Sheng and Jin, Kedu and Bai, Lei and Qian, Quan and Chen, Qin and Gao, Qiang and Sun, Siqi and Gao, Zhangyang},
  title={{SCALE}: Scalable Conditional Atlas-Level Endpoint Transport for Virtual Cell Perturbation Prediction},
  year={2026},
  journal={arXiv preprint arXiv:2603.17380v3}
}

@article{liberzon2015hallmark,
  title={The {Molecular Signatures Database} ({MSigDB}) hallmark gene set collection},
  author={Liberzon, Arthur and Birger, Chet and Thorvaldsd{\'o}ttir, Helga and Ghandi, Mahmoud and Mesirov, Jill P. and Tamayo, Pablo},
  journal={Cell Systems},
  volume={1},
  number={6},
  pages={417--425},
  year={2015},
  doi={10.1016/j.cels.2015.12.004}
}

@article{kernfeld2025mean,
  title={A comparison of computational methods for expression forecasting},
  author={Kernfeld, Eric and Yang, Yunxiao and Weinstock, Joshua S and Battle, Alexis and Cahan, Patrick},
  journal={Genome Biology},
  volume={26},
  number={1},
  pages={388},
  year={2025},
  publisher={Springer}
}

@article{ahlmann2024linear,
  title={Deep-learning-based gene perturbation effect prediction does not yet outperform simple linear baselines},
  author={Ahlmann-Eltze, Constantin and Huber, Wolfgang and Anders, Simon},
  journal={Nature Methods},
  volume={22},
  number={8},
  pages={1657--1661},
  year={2025},
  doi={10.1038/s41592-025-02772-6}
}

@article{stark2018responses,
  title={Responses to cytokines and interferons that depend upon {JAKs} and {STATs}},
  author={Stark, George R and Cheon, HyeonJoo and Wang, Yuxin},
  journal={Cold Spring Harbor Perspectives in Biology},
  volume={10},
  number={1},
  pages={a028555},
  year={2018},
  publisher={Cold Spring Harbor Laboratory Press}
}

@article{spencer2006cytokine,
  title={Cytokine receptor-mediated trafficking of preformed {IL-4} in eosinophils identifies an innate immune mechanism of cytokine secretion},
  author={Spencer, Lisa A and Melo, Rossana CN and Perez, Sandra AC and Bafford, Staci P and Dvorak, Ann M and Weller, Peter F},
  journal={Proceedings of the National Academy of Sciences},
  volume={103},
  number={9},
  pages={3333--3338},
  year={2006},
  publisher={National Academy of Sciences}
}

@article{gutierrez2024hipporag,
  title={{HippoRAG}: Neurobiologically inspired long-term memory for large language models},
  author={Guti{\'e}rrez, Bernal J and Shu, Yiheng and Gu, Yu and Yasunaga, Michihiro and Su, Yu},
  journal={Advances in Neural Information Processing Systems},
  volume={37},
  pages={59532--59569},
  year={2024}
}

@article{replogle2022mapping,
  title={Mapping information-rich genotype-phenotype landscapes with genome-scale {Perturb-seq}},
  author={Replogle, Joseph M and Saunders, Reuben A and Pogson, Angela N and Hussmann, Jeffrey A and Lenail, Alexander and Guna, Alina and Mascibroda, Lauren and Wagner, Eric J and Adelman, Karen and Lithwick-Yanai, Gila and others},
  journal={Cell},
  volume={185},
  number={14},
  pages={2559--2575.e28},
  year={2022},
  publisher={Elsevier}
}

@article{zhang2026tahoe,
  title={{Tahoe-100M}: Mapping drug-induced molecular phenotypes at single-cell resolution},
  author={Zhang, Jesse and Ubas, Airol A and Svensson, Valentine and Thomas, Nicole and Subramanyam, Vishvak and Carpenter, Christopher and Winters, Aidan and de Borja, Richard and Teyssier, Noam and Thakar, Neha and others},
  journal={Cell},
  volume={189},
  number={19},
  pages={5945--5961.e8},
  year={2026},
  publisher={Elsevier}
}

@article{inecik2022multicpa,
  title={{MultiCPA}: Multimodal compositional perturbation autoencoder},
  author={Inecik, Kemal and Uhlmann, Andreas and Lotfollahi, Mohammad and Theis, Fabian},
  journal={bioRxiv},
  doi={10.1101/2022.07.08.499049},
  year={2022},
  publisher={Cold Spring Harbor Laboratory}
}

@article{chen2023blood,
  title={{Group A Streptococcus} induces {CD1a}-autoreactive {T} cells and promotes psoriatic inflammation},
  author={Chen, Yi-Ling and Ng, Jessica Soo Weei and Ottakandathil Babu, Rosana and Woo, Jeongmin and Nahler, Janina and Hardman, Clare S and Kurupati, Prathiba and Nussbaum, Lea and Gao, Fei and Dong, Tao and others},
  journal={Science Immunology},
  volume={8},
  number={84},
  pages={eadd9232},
  year={2023},
  publisher={American Association for the Advancement of Science}
}

\clearpage
\appendix
\onecolumn
\section*{Appendix Contents}
\begingroup
\hypersetup{hidelinks}
\newcommand{\appentry}[2]{\noindent\hyperref[#1]{\makebox[2.7em][l]{\ref*{#1}}#2}\nobreak\dotfill\hyperref[#1]{\pageref*{#1}}\par}
\newcommand{\appgroup}[2]{\smallskip{\bfseries\appentry{#1}{#2}}}
\newcommand{\appitem}[2]{{\leftskip=1.4em\appentry{#1}{#2}}}
\small
\noindent\begin{minipage}{\linewidth}
\appgroup{app:method}{Method Details}
\appitem{app:priors}{Biological Priors and Architecture}
\appitem{app:architecture}{Propagation and Mechanism Attention}
\appitem{app:agent-details}{Agent Decisions and Calibration}
\appitem{app:optimization}{Training and Model Selection}
\appgroup{app:datasets}{Datasets}
\appitem{app:data-sources}{Perturbations and Matched Controls}
\appitem{app:preprocessing}{Preprocessing and Feature Selection}
\appitem{app:splits}{Data Splits}
\appgroup{app:experiments}{Baselines and Evaluation}
\appitem{app:baselines}{Baseline Implementations}
\appitem{app:metrics}{Evaluation Metrics}
\appitem{app:ablation-protocol}{Ablations and Case Studies}
\appgroup{app:results}{Supplementary Results}
\appitem{app:parse-results}{RNA Benchmark Results}
\appitem{app:additional-results}{Population Calibration}
\appitem{app:training-controls}{Training Strategies on Parse10M}
\end{minipage}\par
\endgroup
\medskip

\section{Method Details}
\label{app:method}

\subsection{Biological Priors and Architecture}
\label{app:priors}

OmniPath~\citep{turei2021omnipath} provides ligand--receptor associations and signed intracellular interactions.
We initialize the TF--gene projection with regulatory annotations from CollecTRI, DoRothEA, and TRRUST~\citep{muller2023collectri,garcia2019dorohea,han2018trrustv2}.
For proteins with sequence data, we average the frozen ESM C 600M~\citep{candido2026esmc} embeddings over residues.
Features representing the same molecule share an identity embedding across panels. An assay embedding distinguishes measurement modalities.

\begin{center}
\small
\begin{tabular*}{\linewidth}{@{\extracolsep{\fill}}lr@{\hskip 3em}lr@{}}
\toprule
Representation & Dimension & Architecture & Count \\
\midrule
Feature and perturbation tokens & 128 & Transformer blocks & 2 \\
Cellular context & 128 & Heads per attention module & 4 \\
Local molecular evidence & 32 & Signed graph attention layers & 2 \\
Protein memory and signaling states & 64 & Maximum two-hop proteins per branch ($K$) & 5 \\
\bottomrule
\end{tabular*}
\end{center}

\subsection{Propagation and Mechanism Attention}
\label{app:architecture}

\paragraph{Signed graph attention.}
For a fixed cell $i$ and receptor branch $b$, write $z_p=z_{ibp}$ as in Eq.~\eqref{eq:protein-read}.
We normalize each nonzero row of $A$, $B$, and $T$ to unit $\ell_2$ norm and use $\widetilde A_{bp}=2A_{bp}$ in Eq.~\eqref{eq:initial-signal}.
Parameters are shared across branches within each layer.
For a receiver $v$ with incoming neighbors $\mathcal I_v$, the attention weight on $p\to v$ is
\begin{equation}
 \lambda_{pv}=\frac{(W_Q z_v)^\top W_K(z_p+h_p)}{\sqrt{D_{\rm sig}}}+\beta_{\epsilon_{pv}},
 \qquad
 \alpha_{pv}=\frac{\exp(\lambda_{pv})}{1+\sum_{p'\in\mathcal I_v}\exp(\lambda_{p'v})}.
\end{equation}
Here $h_p$ is the sender state and $\beta_{\epsilon_{pv}}$ is a learned bias for the edge sign.
The extra term in the denominator assigns weight to a null sender. A receiver can therefore attenuate even a single input.
The value projection $W_V$ in Section~\ref{sec:mechanism-memory} includes a factor of two.

In the first layer, only direct neighbors send messages, so $\mathcal I_v=\{p\in\mathcal N_b:B_{pv}\ne0\}$.
For $v\in\mathcal S_{ib}$, the update is
\begin{equation}
 h_v^{(1)}=h_v^{(0)}+2\chi_v\sigma(z_v)\odot
 \tanh\!\left(\sum_{p\in\mathcal I_v}\mathbf m_{p\to v}\right),
 \qquad
 \chi_v=\begin{cases}
 1,&v\in\mathcal N_b,\\
 2\sigma\!\left(\sqrt{D_{\rm sig}}\cos(q_{ib},k_{iv})\right),&v\in\mathcal S_{ib}\setminus\mathcal N_b.
 \end{cases}
\end{equation}
The sigmoid $\sigma$ gates the incoming signal. For two-hop proteins, $\chi_v$ also weights the signal by the compatibility used in Eq.~\eqref{eq:protein-ranking}.

In the second layer, TF $t$ receives messages from $\mathcal I_t=\{p\in\mathcal S_{ib}:T_{pt}\ne0\}$.
Its representation is $z_t=W_e e_t+W_o\ell_{it}+W_{\rm bg}h_c$.
For each protein $p$ with targets $\mathcal T_p=\{t:T_{pt}\ne0\}$, the memory token is a projection of
\begin{equation}
 h_p^{(1)}+\frac{1}{\sqrt{|\mathcal T_p|}}\sum_{t\in\mathcal T_p}
 2\sigma(z_t)\odot\tanh(\mathbf m_{p\to t}).
\end{equation}
Proteins without TF targets contribute $h_p^{(1)}$ alone.

\paragraph{Mechanism cross-attention.}
Each head scores a feature query $q'_{ij}$ against a retrieved protein key $k'_{ibp}$ as
$4\cos(q'_{ij},k'_{ibp})+\kappa_{ib}-\log|\mathcal S_{ib}|$,
where $\kappa_{ib}$ is six times the cosine similarity between the projected branch input and the receptor key.
The term $-\log|\mathcal S_{ib}|$ corrects for differences in the number of proteins per branch.
A softmax over the retrieved tokens and a null token with zero score and value gives the readout weights.

\subsection{Agent Decisions and Calibration}
\label{app:agent-details}

\paragraph{Eligible records.}
Each dataset has its own archive of training responses. We exclude the query sample and records with the same donor, perturbation, and context as the query.
For Parse10M, a single reference combines at least two other donors matched by cytokine and cell type.
We average their changes in detection frequency and in the mean and standard deviation of positive expression.

For the other datasets, we group records by whether they match both perturbation and context, only the perturbation, or only the context (Figure~\ref{fig:overview}b).
The first group uses other donors. In each remaining group we use the query donor alone if eligible records exist. Chen Blood excludes the query donor from all groups.
Both matching criteria require the same time point and observation unit. Perturbation matching also requires the same intervention and dose. Context matching accounts for cell type, tissue, culture conditions, and background treatment and dose.

\paragraph{Similarity scores.}
We center control means on the training average, scale each feature, and apply the inverse hyperbolic sine.
$S_{\rm ctrl}$ averages cosine similarities across shared modalities.
$S_{\rm pert}$ combines pathway and sequence cosine similarities with weights 0.65 and 0.35, respectively. If only one is available, it receives unit weight.
For combinations with shared components, we take the larger of this score and the cosine similarity between component indicators. Chen Blood uses condition identity.

\paragraph{Revision and verification.}
The candidate scorer uses the feature state, modality, control measurements, initial prediction, source, response statistics, donor count, and similarity scores.
During joint training and at inference on Chen Blood, the agent can use $\bar y_{\mathrm{match}}$ alongside the response change candidates.
It scores this candidate relative to the query control mean and uses $\bar y_{\mathrm{match}}$ directly in the mixture.
A positive acceptance logit enables revision, and a separate sigmoid gives $g^{(1)}$.
For each cell and modality, the agent ranks revised features by
\begin{equation}
 R=\frac{|b^{(1)}-\mu_1|}{\tau+\nu},
 \qquad
 \nu^2=\sum_k\pi_k^{(1)}
 \left[\frac{\sigma_k^2}{n_k}+(\delta_k-\bar\delta)^2\right],
 \qquad
 \bar\delta=\sum_k\pi_k^{(1)}\delta_k .
\end{equation}
Here $\tau$ is the feature scale, $\sigma_k$ is the response standard deviation, and $n_k$ counts contributing donors.
For response candidates, $\delta_k$ is given by Eq.~\eqref{eq:donor-read}. For a treated mean, $\delta_k$ is its difference from the query control mean.
On Parse10M, $\nu$ is the standard error of the cross-donor mean.

The second query encodes the first mixing weight, the remaining discrepancy, and the change already made. For up to 200 features with the largest discrepancies, we use $\psi(x)=\operatorname{asinh}(x/\tau)$ and compute
\begin{equation}
 f=\bigl(g^{(1)},\psi(b^{(1)}-\mu_1),\psi(\mu_1-\mu_0)\bigr)^\top,
 \qquad q^{(2)}=\operatorname{LayerNorm}(h)+W_q f .
 \label{eq:second-query}
\end{equation}
The agent rereads the protein keys and values of the final layer to update the candidate scores and mixing logit.
A positive verification logit selects $\mu_2$ in Eq.~\eqref{eq:agent-revision}. Otherwise the agent keeps $\mu_1$.

\paragraph{Parse10M hurdle readout.}
For each gene, donor adaptation uses $o_d=\operatorname{mean}_{t}(\Delta_{d,t}-\bar\Delta_{-d,t})$, where $t$ ranges over other cytokines tested in the same cell type and $\bar\Delta_{-d,t}$ is the mean response of the other donors.
When such records exist, we divide $o_d$ by the mean positive expression in matched controls (or one if all values are zero), add it to the retrieved change in detection frequency, and clip the result to $[-1,1]$.
The retained gate mixes both detection probabilities and expected expression values.
Given the resulting probability $p$ and expectation $\mu$, we sample $Z\sim\operatorname{Bernoulli}(p)$ and return $Z\mu/p$ for $p>0$ and zero otherwise.

\paragraph{Population calibration.}
At inference on HIRISA, Wood, DOGMA, Caron, and nELISA, we exclude the matched treated mean from both agent decisions and use it to calibrate the final population mean (Appendix~\ref{app:additional-results}).
Parse10M and Chen Blood use the agent output directly.

\subsection{Training and Model Selection}
\label{app:optimization}

\paragraph{Optimization.}
Stage~1 uses 6,000 updates on Parse10M (seed 43), with 16 conditions per update.
Stage~2 transfers the shared parameters from the last Stage~1 checkpoint, initializes new modality streams from the RNA stream, and resets the optimizer for 2,000 joint updates (seed 61).
Both stages use AdamW with weight decay $0.001$ and gradient norm clipping at 2.
Peak learning rates for the decoder, Mechanism Memory, and agent are $(1,2,1)\times10^{-4}$ in Stage~1 and $(3,1,15)\times10^{-5}$ in Stage~2.
After 100 warmup steps in Stage~1 and 25 in Stage~2, cosine decay reduces each rate to 10\% of its peak.

\paragraph{Sampling.}
Stage~1 omits experimental records for 1,000 updates, then increases their inclusion probability linearly to 0.5 over 500 updates.
During this ramp, eligible features use a mixing weight of 0.1. The next 500 updates interpolate linearly to the learned weight.
Stage~2 uses the learned policy from the start and drops records with probability 0.5.
Each Stage~2 update samples one dataset according to the probabilities below.
The cell limits apply separately to each control and treated population. For Parse10M groups with fewer than 20 cells, we resample to obtain 20 draws. We process cells in blocks of 24, or 32 for Chen Blood.

\begin{center}
\small
\begin{tabular*}{\linewidth}{@{\extracolsep{\fill}}lrrrrrr@{}}
\toprule
& \multicolumn{3}{c}{Sampling per update} & \multicolumn{3}{c}{Response scale factor $\gamma_{D,m}$} \\
\cmidrule(lr){2-4}\cmidrule(l){5-7}
Dataset & Probability & Conditions & Cells & RNA & ADT & Secreted \\
\midrule
Parse10M   & 24\%   & 16 & 128 & 1.000 & -- & -- \\
HIRISA     & 12\%   & 8 & 64 & 1.682 & -- & -- \\
Wood       & 15\%   & 8 & 64 & 2.244 & -- & -- \\
DOGMA      & 12\%   & 8 & 64 & 2.191 & 2.931 & -- \\
Caron      & 6\%    & 4 & 64 & 2.252 & 1.617 & -- \\
Chen Blood & 2.5\%  & 2 & 32 & 1.429 & 8.733 & 24.503 \\
nELISA     & 28.5\% & 16 & -- & -- & -- & 12.086 \\
\bottomrule
\end{tabular*}
\end{center}

\paragraph{Response scaling.}
Let $s_j$ denote the pooled training standard deviation of feature $j$ after applying a lower bound. We use $u_j=\sqrt{s_j}$ for single cells and $u_j=s_j$ for wells.
For each dataset and modality, we compute the root mean square of $\Delta_j/u_j$ over measured features in each training condition.
The ratio of the median across conditions to the corresponding Parse10M median gives $\gamma_{D,m}$.
Mean prediction errors use the scale $u_j\gamma_{D,m}$.
The evaluation metrics use the expression and protein scales in Appendices~\ref{app:preprocessing} and~\ref{app:parse-results}.

\paragraph{Modality losses.}
The following weights define the contributions to $\mathcal L_m$ of Eq.~\eqref{eq:training-objective}.
For the population mean, we use squared error on single-cell datasets and Huber loss with threshold 1 on nELISA.
On Parse10M, the hurdle head uses binary cross-entropy for detection and a smooth $\ell_1$ loss on positive expression weighted by the observed detection frequency.
The mean term uses expected RNA abundance. The energy term uses sampled profiles.
All other panels use continuous readouts.

\begin{center}
\small
\begin{tabular*}{\linewidth}{@{\extracolsep{\fill}}lrrrrrrr@{}}
\toprule
Readout & Detection & Positive & Mean & Energy & Marginal & $1-r$ & Amplitude \\
\midrule
Parse10M RNA & 1 & 0.5 & 4 & 0.5 & -- & -- & -- \\
Other single-cell measurements & -- & -- & 4 & 0.5 & 0.25 & 0.15 & 0.08 \\
nELISA wells & -- & -- & 8 & -- & -- & 0.15 & -- \\
\bottomrule
\end{tabular*}
\end{center}

For predicted and observed profiles $U,V$ scaled by $u_j$ across $F$ measured features, the energy loss is
\[
 \mathcal E(U,V)=
 \frac{\mathbb E\|U-V\|_2-\tfrac12\mathbb E\|U-U'\|_2-\tfrac12\mathbb E\|V-V'\|_2}{\sqrt F}.
\]
Each expectation averages all pairs, including self-pairs within each population. The marginal term averages $\mathcal E$ over individual features.
We compute the stabilized Pearson correlation $r$ after scaling response changes by $u_j\gamma_{D,m}$.
For the amplitude term, we scale predicted and observed changes $\hat d,d$ by $u_j$ for RNA and ADT and by $u_j\gamma_{D,m}$ for single-cell secretion.
The penalty is $\bigl[\langle\hat d-d,d\rangle/(\|d\|_2^2+0.01F)\bigr]^2$.
Single-cell losses use the reliability weight $n_{\rm eff}/(n_{\rm eff}+15)$, where $n_{\rm eff}^{-1}=n_{\rm ctrl}^{-1}+n_{\rm treated}^{-1}$.
Chen Blood also uses an ADT mean squared error scaled by $s_j$ with weight 4.

\paragraph{Joint distribution matching.}
For DOGMA, Caron, and Chen Blood, we concatenate the modalities measured in the same cell after dividing each feature by $s_j$ and each modality by the square root of its width.
Joint MMD uses Gaussian kernels with bandwidths 0.25, 1, and 4 and weight $\lambda_{\rm joint}=0.1$.

\paragraph{Auxiliary supervision.}
With experimental records, Parse10M combines the revised and initial losses in a $2:1$ ratio.
For continuous readouts with experimental records, the initial prediction receives a weight of 0.25 on mean error and, where applicable, amplitude.
For Caron and nELISA, we also compare two perturbations on the same controls. We withhold experimental records and match the difference between their initial predictions to the observed difference.
We divide the mean squared error of this contrast by the mean squared observed difference plus $0.0004$. Its weight is 0.05 for Caron and 0.015 for nELISA.

\paragraph{Decision loss.}
The decision gain in Eq.~\eqref{eq:action-gain} compares population means with scale $\tau_{{\rm loss},j}=s_j\gamma_{D,m}$. At each round, binary cross-entropy for the target $\mathbf 1\{G>0\}$ has weight $\min(1,|G|)$, with $G$ held constant during backpropagation.
A scaled squared error supervises each proposed response, including proposals the agent rejects.
We use $\lambda_{\rm agent}=0.05$.

\paragraph{Model selection.}
We evaluated Stage~2 checkpoints every 100 updates on the five datasets with validation splits (Parse10M, HIRISA, Wood, Chen Blood, and nELISA; DOGMA and Caron have no validation split).
For each modality, we divided the normalized response MSE by that of a zero-change prediction and averaged the ratios first over modalities within each dataset and then equally across datasets.
We selected the checkpoint at update 1,600, which achieved the lowest mean relative validation MSE.

\FloatBarrier
\section{Datasets}
\label{app:datasets}
\subsection{Perturbations and Matched Controls}
\label{app:data-sources}

In Table~\ref{tab:dataset-splits}, a single-cell condition pairs a treated population with controls from the same donor and cellular context. Each nELISA condition corresponds to one treated well.

\begin{table}[!htbp]
\centering
\caption{Measured features and data splits. Counts refer to matched cell populations for single-cell datasets and treated wells for nELISA. A dash denotes an unmeasured modality or no validation split.}
\label{tab:dataset-splits}
\small
\setlength{\tabcolsep}{3pt}
\begin{tabular*}{\linewidth}{@{\extracolsep{\fill}}lrrlrrrrrr@{}}
\toprule
& & & & \multicolumn{3}{c}{Measured features} & \multicolumn{3}{c}{Conditions or wells} \\
\cmidrule(lr){5-7}\cmidrule(l){8-10}
Dataset & Donors & Perturbations & Time & RNA & ADT & Secreted & Train & Val. & Test \\
\midrule
Parse10M & 12 & 90 & 24~h & 2,000 & -- & -- & 14,447 & 287 & 4,452 \\
HIRISA & 5 & 4 & 21~h & 2,000 & -- & -- & 207 & 69 & 76 \\
Wood & 12 & 7 & 48~h & 2,000 & -- & -- & 321 & 67 & 71 \\
DOGMA & 2 & 3 & 12~h & 3,644 & 154 & -- & 24 & -- & 18 \\
Caron & 3 & 2 & 12~h & 3,739 & 130 & -- & 16 & -- & 8 \\
Chen Blood & 6 & 2 & 6~h & 1,067 & 37 & 2 & 4 & 2 & 2 \\
nELISA & 6 & 80 & 24~h & -- & -- & 191 & 3,832 & 960 & 958 \\
\bottomrule
\end{tabular*}
\end{table}

\paragraph{Transcriptomes.}
Parse10M~\citep{oesinghaus2025parse10m} covers 18 immune cell types. Each cytokine treatment is matched to PBS controls of the same cell type.
HIRISA~\citep{moss2025hirisa} profiles four interferons in eight immune cell types from enriched blood cultures.
Wood~\citep{wood2026wood} covers 17 PBMC cell types across two experimental batches.
We retain IFN-$\alpha$, IL-10, IL-1$\beta$, IL-2, IL-4, TGF-$\beta$1, and TNF-$\alpha$.
HIRISA and Wood use unstimulated cells from the corresponding cultures.

\paragraph{Paired RNA and surface proteins.}
The CITE-seq arm of DOGMA~\citep{xu2022dogma} compares PGE$_2$, TGF-$\beta$1, and their combination.
All arms share a background of CD3/CD28/CD2 activation, IL-1$\beta$, and IL-23. Cells exposed to this background alone serve as controls.
We infer donor and treatment labels from sample hashtags. The training donor contributes eight cell populations, including NK cells and double-positive T cells. The test donor contributes six T-cell subsets.
Caron~\citep{caron2026caron} profiles monocytes and macrophages from blood, jejunum, lung, and spleen.
We compare each treatment (IL-4 or the combination of LPS and IFN-$\gamma$) with unstimulated cells from the same tissue.

\paragraph{Single-cell and culture-level secretion.}
Chen Blood~\citep{chen2023blood} includes 8,982 T cells from batch B3 of GSE206326.
CD1a-auto and CD1a-GAS each use unstimulated cells from the same donor as controls.
Alongside RNA and ADT, the assay measures secretion of IL-22 and IFN-$\gamma$ in individual cells.
We encode the conditions separately and use CD3D, CD3E, CD3G, and CD247 as a common proxy for T-cell receptor signaling.
nELISA~\citep{dagher2025nelisa} measures proteins in PBMC culture supernatants across 12 activation and dose settings.
Each treated well is matched to 17 or 18 controls from the same donor, plate, and activation background.

\subsection{Preprocessing and Feature Selection}
\label{app:preprocessing}

\paragraph{Measurement scales.}
For training, we divide RNA counts by the cell's library size, multiply by 10,000, and apply $\log(1+x)$.
For Chen Blood, we use the authors' total RNA count per cell because the released matrix contains a subset of genes.
We apply the Seurat centered log-ratio transformation to ADT counts within each cell and $\log(1+x)$ to Chen Blood secretion counts.
For nELISA, we subtract the matched control mean on the scale provided by the authors. We mask invalid measurements, cross-reactive channels, and the protein added to the well.

\paragraph{RNA panels.}
Parse10M uses the 2,000 genes in the PerturbDiff release~\citep{yuan2026perturbdiff}.
For HIRISA and Wood, the initial filter requires at least 20 treated cells and 20 matched controls per condition. Appendix~\ref{app:parse-results} specifies the additional filter for the RNA benchmark.
Among genes detected in at least ten training cells, we select 2,000 highly variable genes using the Seurat dispersion criterion in Scanpy with 20 expression bins.
We rank genes by the number of training donors in whose top 2,000 they appear, breaking ties by mean normalized dispersion.
DOGMA and Caron each combine 2,000 variable genes selected on training donors SB775372 and D667, respectively, with measured signaling genes and genes encoding ADT targets.
Chen Blood uses the 1,067 genes shared with the Parse10M panel.

\subsection{Data Splits}
\label{app:splits}

\paragraph{Held-out donor--perturbation pairs.}
For Parse10M, we follow STATE~\citep{adduri2026state} and PerturbDiff~\citep{yuan2026perturbdiff}.
All 12 donors contribute to training. For donors 1, 4, 9, and 12, we reserve four cytokines for validation and 62 for testing.
Of 14,448 training groups, 14,447 have matched controls.
Of the 287 validation conditions, 223 have at least 20 cells in each population and enter checkpoint selection.
The full RNA benchmark includes all 4,452 test conditions across 248 donor--cytokine pairs.

For Caron, we hold out IL-4 for D674 and LPS plus IFN-$\gamma$ for D681 across all four tissues.
Training includes the other perturbation for each donor and both perturbations for D667.
Controls are shared within a donor and tissue.

\paragraph{Held-out donors.}
For the other five datasets, training and evaluation donors are disjoint.
Wood contributes four training donors, one validation donor, and one test donor per batch.
In Chen Blood, each training donor contributes one treated condition and each evaluation donor contributes both.

\begin{center}
\small
\begin{tabular*}{\linewidth}{@{\extracolsep{\fill}}lrll@{}}
\toprule
Dataset & Training donors & Validation IDs & Test IDs \\
\midrule
HIRISA & 3 & 2616BW & 6811BW \\
Wood & 8 & 467, 643 & 464, 645 \\
DOGMA & 1 & -- & SB775393 \\
Chen Blood & 4 & PS3025 & PS3023 \\
nELISA & 4 & 5 & 6 \\
\bottomrule
\end{tabular*}
\end{center}

\FloatBarrier
\section{Baselines and Evaluation}
\label{app:experiments}
\subsection{Baseline Implementations}
\label{app:baselines}

\paragraph{Parse10M.}
We evaluated both stages of CytoMemOmics locally. We trained PerturbEnergy-Lang with its PBMC configuration for up to 60,000 updates. We evaluated checkpoints every 1,000 updates and selected update 39,000, which minimized validation MSE between predicted and observed condition means.
We took the other scores from Table~4 of \citet{yuan2026perturbdiff}, using the fine-tuned PerturbDiff model, and Table~2 of \citet{chen2026scale} for SCALE.
We exclude SCALE from rankings because the split, control matching, and expression scale differ.

\paragraph{HIRISA and Wood.}
Linear adds a perturbation-specific mean shift estimated from the training cells to each control profile.
Each neural baseline trains on the target dataset for 8,000 updates. We select the checkpoint with the lowest validation MSE between condition means at 1,000-update intervals.
We use local implementations of STATE, CPA, and CellFlow, the PerturbDiff denoiser, the PBMC configuration of PerturbEnergy-Lang, and a frozen scGPT encoder with a trainable prediction head.
CPA performs three discriminator updates per model update.

\paragraph{Multi-omics baselines.}
In Table~\ref{tab:native-reference}, the Mean baseline averages changes from matched controls, weighting training donors equally.
Ridge, $k$NN, and MLP use perturbation and context labels plus up to 32 principal components of control means and log-transformed variances.
The MLP has two hidden layers of width 64 and trains for up to 600 updates.
Validation error selects the ridge penalty from $\{0.1,1,10,100\}$ and $k$ from $\{1,3,5\}$. DOGMA and Caron have no validation split, so we use a penalty of 10, $k=3$, and the MLP at update 600.

\paragraph{Paired modalities.}
On DOGMA and Caron, we train MultiPert~\citep{zhao2026multipert} for 100 epochs with 64-dimensional one-hot perturbation labels and batches of 512 cells.
The two MultiCPA~\citep{inecik2022multicpa} variants use a Gaussian variational autoencoder with concatenation or a product of experts and batches of 128 cells.
On DOGMA and Caron, we use the final epoch (100) for MultiPert and both MultiCPA variants. On Chen Blood, MultiCPA decodes RNA separately and surface and secreted proteins jointly. We evaluate each modality every five epochs. Mean relative validation MSE across the three modalities selects epoch 90 for both variants.

\subsection{Evaluation Metrics}
\label{app:metrics}

\paragraph{RNA benchmark.}
PCC correlates predicted and observed mean expression profiles. PDCorr applies the same Pearson correlation after subtracting the control mean.
For each prediction, we rank the $N$ observed groups by distance (Appendix~\ref{app:parse-results}). If the correct group ranks $r$ starting at 1, then $\mathrm{PDS}=1-(r-1)/N$.
We average PDS across groups separately for $\ell_1$, $\ell_2$, and cosine distances.

\paragraph{Multi-omics benchmark.}
Table~\ref{tab:native-reference} uses all test conditions. Per condition, we sample up to 128 controls on DOGMA and Caron (seed 42), average eight batches of 32 controls on Chen Blood (seed 701), and use all matched control wells on nELISA.
Appendix~\ref{app:additional-results} describes population calibration.

We compare changes from the control mean across measured features, weighting conditions or wells equally.
MSE and MAE use the scales in Appendix~\ref{app:preprocessing}. Correlations require nonconstant vectors with at least three features, excluding the two Chen Blood secretion channels. Spearman uses average ranks for ties.
DirAgr measures the fraction of nonzero observed changes with the correct predicted sign. A zero prediction counts as a mismatch.

\subsection{Ablations and Case Studies}
\label{app:ablation-protocol}

\paragraph{Test conditions.}
Tables~\ref{tab:readout-reference} and~\ref{tab:agent-ablations} use the frozen Stage~2 checkpoint at update 1,600 before calibration.
We sample one condition per Parse10M cytokine and one well per nELISA perturbation (seed 42), giving 62 conditions and 80 wells. We retain all test conditions on HIRISA (76), Wood (71), DOGMA (18), and Caron (8).
All settings use the same two draws of up to 24 matched controls (seeds 42 and 73). We average squared errors over measured features, then over conditions and draws.

\paragraph{Memory ablations.}
Disabling mechanism attention blocks messages to the decoder and the agent's second read. Removing Mechanism Memory also removes the response shift. Both retain the perturbation encoder.
Without Experiment Memory, the agent returns $\mu_0$.

\paragraph{Agent ablations.}
We test uniform source weights with the learned gate and learned weights with one fixed revision at $g=0.5$. Removing the controller combines uniform weights with one revision at $g=0.5$ or $g=1$.
Parse10M offers a single candidate per feature, so Table~\ref{tab:agent-ablations} compares source selection on the other five datasets in Table~\ref{tab:readout-reference}.

\paragraph{Biological case studies.}
The Parse10M panel includes 18 genes from the Hallmark interferon-$\alpha$ response set~\citep{liberzon2015hallmark}.
We ranked interferons and interleukins separately by the observed mean change across these genes. Figure~\ref{fig:biological-cases}a shows the top two interferons and the top and bottom two interleukins.
Panels~a and~c use the pooled test means in Appendix~\ref{app:parse-results}.
Panel~c labels the three largest positive and two most negative observed differences across 2,000 genes.
Panel~b shows IFN-$\omega$ responses for the 13 cell types measured under both interferons in all four test donors. For each cell type, we average predictions over two draws of 32 matched controls per donor, then across donors.
For the correlation, we center each gene across cell types separately in the observed and predicted matrices and compare the resulting 234 entries.

For Figure~\ref{fig:il2ra}, we evaluated 137
gene--antibody pairs in DOGMA, keeping experimental
records and calibration coefficients fixed.
We averaged predictions over four draws of up to
128 matched controls and computed RMSE across
six T-cell subsets.
We show \textit{IL2RA}/CD25 as a representative pair with
divergent RNA and surface-protein responses across T-cell subsets,
where branch masking produces consistent effects across subsets
and control draws.
\clearpage
\section{Supplementary Results}
\label{app:results}
\subsection{RNA Benchmark Results}
\label{app:parse-results}

\paragraph{Parse10M.}
We group test cells by cytokine as in \citet{yuan2026perturbdiff} (Tables~\ref{tab:scale-pbmc} and~\ref{tab:parse-de}).
For prediction, each treated group uses PBS controls matched by donor and cell type.
For scoring, we pool 2,260,453 treated cells from 4,452 test conditions into 62 cytokine groups across donors and cell types. All groups share the same 629,701 PBS controls.
We sample RNA profiles from the hurdle head of each checkpoint (S1 and S2), clip negative PerturbEnergy-Lang predictions to zero, and evaluate on the $\log(1+\mathrm{CP3320})$ scale. CP3320 denotes counts per 3,320 total transcripts per cell.

Using Cell-Eval 0.6.6, we run Wilcoxon tests with tie correction and apply the Benjamini--Hochberg procedure to 124,000 cytokine--gene pairs separately for observed and predicted cells.
Genes with $q<0.05$ define the significant sets.
DirAgr and LFC $r_s$ use genes significant in the observations. DEOver and DEPrec use the observed and predicted significant set sizes, respectively, as cutoffs.
AUROC and AUPRC rank genes by predicted significance.
ES is the Spearman correlation of significant gene counts across cytokines, and $R^2$ uses global mean profiles.
We average the remaining scores over cytokines and report the square root of the mean MSE as RMSE.

\begin{table}[!htbp]\centering\footnotesize
\caption{RNA prediction on Parse10M across 62 test cytokines. S1 and S2 denote the two training stages. Lower MSE and MAE are better. We exclude SCALE from rankings because its evaluation protocol differs. Bold and underline indicate the best and second-best scores, respectively.}
\label{tab:scale-pbmc}
\begin{tabular*}{\linewidth}{@{\extracolsep{\fill}}lrrrrrrr@{}}
\toprule
Method & MSE$\downarrow$ & MAE$\downarrow$ & PDCorr & DEOver & DEPrec & LFC $r_s$ & DirAgr \\
\midrule
Linear & 0.000444 & 0.009000 & 0.6460 & 0.5490 & 0.5810 & 0.3660 & 0.6660 \\
Mean & 0.000849 & 0.013000 & 0.6420 & 0.5640 & 0.5440 & 0.4780 & 0.7400 \\
CPA & 0.011000 & 0.052000 & 0.1810 & 0.4880 & 0.5150 & 0.3690 & 0.5390 \\
STATE & 0.000141 & 0.005000 & 0.7960 & 0.5120 & 0.5470 & 0.6020 & 0.7890 \\
CellFlow & 0.000358 & 0.009000 & 0.6280 & 0.2700 & 0.3500 & 0.3770 & 0.6520 \\
PerturbDiff & 0.000315 & 0.008000 & 0.7050 & 0.5330 & 0.5880 & 0.4310 & 0.7010 \\
SCALE & 0.006700 & 0.032000 & 0.6430 & 0.4430 & 0.5280 & 0.2270 & 0.6790 \\
PerturbEnergy-Lang & 0.000709 & 0.013886 & 0.4072 & 0.5638 & 0.6318 & 0.5299 & 0.5689 \\
\cmidrule(lr){1-8}
CytoMemOmics S1 & \underline{0.000117} & \underline{0.004453} & \underline{0.8596} & \underline{0.6679} & \underline{0.6843} & \underline{0.7904} & \underline{0.8526} \\
CytoMemOmics S2 & \textbf{0.000114} & \textbf{0.004314} & \textbf{0.8621} & \textbf{0.6871} & \textbf{0.6964} & \textbf{0.7984} & \textbf{0.8588} \\
\bottomrule\end{tabular*}\end{table}

\begin{table}[!htbp]\centering\footnotesize
\caption{Expression fit, differential expression, and perturbation discrimination on Parse10M. Higher is better for all metrics.}
\label{tab:parse-de}
\begin{tabular*}{\linewidth}{@{\extracolsep{\fill}}lrrrrrrr@{}}
\toprule
Method & $R^2$ & ES & AUPRC & AUROC & PDS$_{\ell_1}$ & PDS$_{\ell_2}$ & PDS$_{\cos}$ \\
\midrule
Linear & 0.9970 & 0.1940 & 0.5910 & 0.5560 & 0.6580 & 0.6700 & 0.9030 \\
Mean & 0.9590 & 0.0110 & 0.5450 & 0.5060 & 0.7300 & 0.7770 & 0.7870 \\
CPA & 0.9190 & -0.1540 & 0.5150 & 0.5000 & 0.5760 & 0.6130 & 0.5970 \\
STATE & 0.9980 & -0.3630 & 0.5470 & 0.5130 & 0.9540 & 0.9430 & \textbf{0.9850} \\
CellFlow & 0.9940 & 0.0420 & 0.3540 & 0.5020 & 0.6390 & 0.6890 & 0.7250 \\
PerturbDiff & 0.9910 & 0.3870 & 0.6690 & 0.6470 & 0.9410 & 0.9590 & \underline{0.9720} \\
PerturbEnergy-Lang & 0.9646 & -0.2525 & 0.6319 & 0.5000 & 0.7235 & 0.8140 & 0.8551 \\
\cmidrule(lr){1-8}
CytoMemOmics S1 & \underline{0.9987} & \textbf{0.7761} & \underline{0.8211} & \underline{0.7134} & \textbf{0.9659} & \textbf{0.9657} & 0.9657 \\
CytoMemOmics S2 & \textbf{0.9993} & \underline{0.7534} & \textbf{0.8384} & \textbf{0.7409} & \underline{0.9657} & \underline{0.9625} & 0.9589 \\
\bottomrule\end{tabular*}\end{table}

\paragraph{HIRISA and Wood.}
We require at least 30 treated cells and five matched controls, retaining 73 of 76 HIRISA conditions and 60 of 71 Wood conditions.
Each group uses all treated cells and up to 300 controls sampled without replacement (seed 0).
We calibrate the Stage~2 means as described in Appendix~\ref{app:additional-results}.
We shift each feature to its calibrated mean, projecting onto the nonnegative simplex when both the original predictions and target means are nonnegative.
We score expected RNA abundance on the $\log(1+\mathrm{CP10K})$ scale and average each metric, including RMSE, over conditions.

We compute LFC $r_s$ and cosine similarity over all genes and DirAgr over genes with nonzero observed changes. The 50 genes with the smallest observed two-sided Wilcoxon $p$-values form the positive set.
We rank predictions by absolute change in mean expression.
DEPrec and DEOver measure precision and Jaccard overlap at 50, respectively.
AUROC and AUPRC use the full ranking.
We compute energy distance and Sinkhorn divergence on up to 512 and 256 cells per population, respectively. Sinkhorn regularization is 0.05, with a common cost scale within each dataset.

\begingroup
\renewcommand{\arraystretch}{0.95}
\begin{table}[!htbp]
\centering
\caption{Agreement between predicted and observed RNA responses on HIRISA and Wood. Higher is better.}
\label{tab:rna-agreement}
\footnotesize
\setlength{\tabcolsep}{2pt}
\begin{tabular*}{\linewidth}{@{\extracolsep{\fill}}lrrrrrrrrrr@{}}
\toprule
Method & PCC & $R^2$ & PDCorr & LFC $r_s$ & Cosine & DirAgr & DEPrec & DEOver & AUROC & AUPRC \\
\midrule
\multicolumn{11}{l}{\textbf{HIRISA}} \\
Linear & 0.8840 & 0.7590 & 0.2765 & 0.1085 & 0.2784 & 0.5503 & 0.1918 & 0.1124 & 0.8327 & 0.2024 \\
scGPT & 0.9432 & 0.8882 & 0.5663 & 0.2233 & 0.5653 & 0.6034 & 0.3578 & 0.2373 & 0.8692 & 0.3720 \\
CPA & 0.9046 & 0.8062 & 0.4751 & 0.3425 & 0.4737 & \underline{0.7343} & 0.2819 & 0.1750 & 0.8903 & 0.2840 \\
STATE & 0.9451 & 0.8885 & 0.5999 & 0.2522 & 0.5996 & 0.6223 & \underline{0.3885} & \underline{0.2650} & 0.8657 & \underline{0.4097} \\
CellFlow & \underline{0.9536} & \underline{0.9060} & 0.5987 & 0.2499 & 0.5982 & 0.6212 & 0.3855 & 0.2633 & 0.8578 & 0.4052 \\
PerturbDiff & 0.9426 & 0.8864 & \underline{0.6423} & \underline{0.3833} & \underline{0.6422} & 0.7067 & 0.3701 & 0.2463 & \underline{0.8974} & 0.3892 \\
PerturbEnergy-Lang & 0.9483 & 0.8942 & 0.6367 & 0.3379 & 0.6377 & 0.6788 & 0.3723 & 0.2494 & 0.8891 & 0.3894 \\
CytoMemOmics & \textbf{0.9581} & \textbf{0.9164} & \textbf{0.6866} & \textbf{0.4251} & \textbf{0.6872} & \textbf{0.7417} & \textbf{0.3984} & \textbf{0.2731} & \textbf{0.9081} & \textbf{0.4269} \\
\midrule
\multicolumn{11}{l}{\textbf{Wood}} \\
Linear & 0.8503 & 0.6396 & 0.2053 & 0.1078 & 0.2042 & 0.5352 & 0.1190 & 0.0668 & 0.7631 & 0.1266 \\
scGPT & 0.9473 & 0.8868 & 0.4931 & 0.2022 & 0.4887 & 0.5621 & 0.3553 & 0.2342 & 0.8492 & 0.3459 \\
CPA & 0.9480 & 0.8825 & 0.5777 & 0.4831 & 0.5738 & \textbf{0.7418} & 0.3393 & 0.2131 & 0.9036 & 0.3234 \\
STATE & 0.9504 & 0.8929 & 0.4869 & 0.1849 & 0.4802 & 0.5524 & 0.3387 & 0.2198 & 0.8327 & 0.3312 \\
CellFlow & 0.9426 & 0.8773 & 0.4351 & 0.1556 & 0.4300 & 0.5419 & 0.3263 & 0.2117 & 0.8194 & 0.3218 \\
PerturbDiff & 0.9542 & 0.8941 & 0.6444 & \underline{0.4975} & 0.6402 & 0.6749 & 0.3933 & 0.2612 & 0.9109 & 0.3851 \\
PerturbEnergy-Lang & \underline{0.9562} & \underline{0.9033} & \underline{0.6598} & 0.4641 & \underline{0.6555} & 0.6793 & \underline{0.4027} & \underline{0.2674} & \underline{0.9120} & \underline{0.3999} \\
CytoMemOmics & \textbf{0.9667} & \textbf{0.9246} & \textbf{0.6760} & \textbf{0.5172} & \textbf{0.6684} & \underline{0.7272} & \textbf{0.4147} & \textbf{0.2780} & \textbf{0.9162} & \textbf{0.4217} \\
\bottomrule
\end{tabular*}
\end{table}

\begin{table}[!htbp]
\centering
\caption{RNA prediction errors and perturbation discrimination on HIRISA and Wood. Lower errors and higher PDS are better.}
\label{tab:rna-error}
\footnotesize
\setlength{\tabcolsep}{2pt}
\begin{tabular*}{\linewidth}{@{\extracolsep{\fill}}lrrrrrr@{}}
\toprule
Method & MSE & MAE & RMSE & PDS$_{\ell_1}\uparrow$ & PDS$_{\ell_2}\uparrow$ & PDS$_{\cos}\uparrow$ \\
\midrule
\multicolumn{7}{l}{\textbf{HIRISA}} \\
Linear & 0.0240 & 0.0533 & 0.1368 & 0.5431 & 0.5534 & 0.6127 \\
scGPT & 0.0109 & 0.0356 & 0.0900 & 0.8473 & 0.8484 & 0.8913 \\
CPA & 0.0200 & 0.0389 & 0.1210 & 0.7846 & 0.7570 & 0.9272 \\
STATE & 0.0106 & 0.0354 & 0.0861 & 0.8527 & 0.8692 & 0.8694 \\
CellFlow & \underline{0.0085} & \underline{0.0336} & \underline{0.0806} & 0.8521 & 0.8623 & 0.8807 \\
PerturbDiff & 0.0111 & 0.0350 & 0.0951 & \underline{0.9467} & \underline{0.9285} & \textbf{0.9844} \\
PerturbEnergy-Lang & 0.0107 & 0.0362 & 0.0929 & \textbf{0.9475} & \textbf{0.9324} & \underline{0.9713} \\
CytoMemOmics & \textbf{0.0081} & \textbf{0.0266} & \textbf{0.0786} & 0.9184 & 0.8996 & 0.9704 \\
\midrule
\multicolumn{7}{l}{\textbf{Wood}} \\
Linear & 0.0386 & 0.0987 & 0.1922 & 0.6417 & 0.6944 & 0.7717 \\
scGPT & 0.0124 & 0.0570 & 0.1049 & 0.8042 & 0.8550 & 0.8972 \\
CPA & 0.0142 & 0.0515 & 0.1143 & 0.9658 & 0.9433 & 0.9650 \\
STATE & 0.0123 & 0.0593 & 0.1057 & 0.7933 & 0.8481 & 0.9075 \\
CellFlow & 0.0144 & 0.0653 & 0.1134 & 0.7889 & 0.8333 & 0.8719 \\
PerturbDiff & 0.0114 & \underline{0.0491} & 0.1042 & \textbf{0.9928} & \textbf{0.9878} & \underline{0.9739} \\
PerturbEnergy-Lang & \underline{0.0108} & 0.0531 & \underline{0.1011} & \underline{0.9900} & \underline{0.9825} & \textbf{0.9775} \\
CytoMemOmics & \textbf{0.0085} & \textbf{0.0442} & \textbf{0.0890} & 0.9419 & 0.9475 & 0.9622 \\
\bottomrule
\end{tabular*}
\end{table}

\begin{table}[!htbp]
\centering
\caption{Distances between predicted and observed RNA distributions on HIRISA and Wood. Lower is better for both metrics.}
\label{tab:rna-distribution}
\small
\begin{tabular*}{\linewidth}{@{\extracolsep{\fill}}lrrrr@{}}
\toprule
& \multicolumn{2}{c}{HIRISA} & \multicolumn{2}{c}{Wood} \\
\cmidrule(lr){2-3}\cmidrule(l){4-5}
Method & Energy distance & Sinkhorn divergence & Energy distance & Sinkhorn divergence \\
\midrule
Linear & 2.5478 & 0.8683 & 3.4296 & 0.8034 \\
scGPT & 1.3340 & 0.8194 & 1.3548 & 0.7463 \\
CPA & 4.9769 & \underline{0.5227} & 6.2147 & \underline{0.3983} \\
STATE & 1.2649 & 0.7907 & \underline{1.3525} & 0.7366 \\
CellFlow & \textbf{1.0961} & 0.7785 & 1.5276 & 0.7849 \\
PerturbDiff & 1.4001 & 0.7779 & 1.3654 & 0.7030 \\
PerturbEnergy-Lang & 5.6221 & \textbf{0.4700} & 8.5956 & \textbf{0.3941} \\
CytoMemOmics & \underline{1.1566} & 0.7850 & \textbf{1.0638} & 0.7188 \\
\bottomrule
\end{tabular*}
\end{table}

\endgroup

\FloatBarrier
\subsection{Population Calibration}
\label{app:additional-results}

\paragraph{Estimating the calibration coefficient.}
Population calibration provides a lightweight post-hoc shrinkage
step that blends the agent's mean prediction with the matched
training-donor mean~$E$ using a single scalar $\alpha_{D,m}$
fit on out-of-donor training predictions of the same frozen
checkpoint. It is applied to CytoMemOmics in the main
tables. Table~\ref{tab:calibration} reports pre-calibration
results on identical control draws, and ablations
(Tables~\ref{tab:readout-reference} and~\ref{tab:agent-ablations})
are evaluated strictly without calibration.
On HIRISA, Wood, Caron, and nELISA, we predict each training condition with its donor excluded from retrieval.
For condition $e$ and feature $j$, let $\bar\mu_{ej}$ be the agent's mean prediction, $Y_{ej}$ the observed treated mean, and $E_{ej}$ the matched treated mean from other training donors.
For each dataset $D$ and modality $m$, we fit a single coefficient by least squares over the set $\Omega_{D,m}$ of matched training pairs $(e,j)$.
At test time, this coefficient determines the contribution of $E$ to the calibrated mean.
\begin{equation}
 \alpha_{D,m}=\operatorname{clip}_{[0,1]}\!
 \left(\frac{\sum_{(e,j)\in\Omega_{D,m}}(E_{ej}-\bar\mu_{ej})(Y_{ej}-\bar\mu_{ej})}
 {\sum_{(e,j)\in\Omega_{D,m}}(E_{ej}-\bar\mu_{ej})^2}\right),
 \qquad
 \widehat\mu_{\rm cal}=\bar\mu+\alpha_{D,m}(E-\bar\mu).
 \label{eq:appendix-state-fit}
\end{equation}
Features without a match retain $\bar\mu$.
DOGMA has only one training donor. We therefore average the two Caron coefficients first, then take the unweighted mean across HIRISA, Wood, Caron, and nELISA. This gives $\alpha=0.2900$ for both DOGMA modalities.

\paragraph{Effect on test predictions.}
Table~\ref{tab:calibration} compares the same agent predictions before and after calibration using the control draws in Appendix~\ref{app:ablation-protocol}.
Calibration reduces MSE on six of the seven panels. On Caron RNA, MSE increases slightly.
For nELISA, this comparison covers one well per perturbation (80 wells), whereas Table~\ref{tab:native-reference} uses all 958 test wells.

\begin{table}[!htbp]
\centering
\caption{Effect of population calibration on test MSE ($\times 10^3$). The two columns use identical control draws and agent decisions. $N$ denotes the number of conditions or wells.}
\label{tab:calibration}
\small
\begin{tabular*}{\linewidth}{@{\extracolsep{\fill}}llrrrr@{}}
\toprule
Dataset & Modality & $N$ & $\alpha_{D,m}$ & Before & After \\
\midrule
HIRISA & RNA & 76 & 0.5608 & 11.127 & 9.347 \\
Wood & RNA & 71 & 0.4573 & 13.584 & 10.290 \\
DOGMA & RNA & 18 & 0.2900 & 4.136 & 3.334 \\
DOGMA & ADT & 18 & 0.2900 & 8.477 & 7.266 \\
Caron & RNA & 8 & 0.1931 & 15.066 & 15.109 \\
Caron & ADT & 8 & 0.0184 & 3.509 & 3.485 \\
nELISA & Secreted & 80 & 0.0361 & 1.287 & 1.278 \\
\bottomrule
\end{tabular*}
\end{table}

\FloatBarrier

\subsection{Training Strategies on Parse10M}
\label{app:training-controls}

Table~\ref{tab:parse-training} compares two ways of continuing training from Stage~1 update 6,000. Both use the same learning rate schedule and random seed.
For an equal training budget, we evaluate both runs after 1,600 additional updates. Validation error reached its minimum at update 600 for continued pretraining and at update 1,600 for joint training.
Continued pretraining uses Parse10M at every update. Joint training samples Parse10M at 367 updates and the other six datasets at the remaining updates.
Continued pretraining gives the highest PDCorr and lowest RMSE. Joint training improves differential expression prediction over continued pretraining on DEPrec, DEOver, AUROC, and AUPRC.

\begin{table}[!htbp]
\centering
\caption{Training strategies evaluated on the full Parse10M test set (Appendix~\ref{app:parse-results}). Bold and underline indicate the best and second-best scores, respectively. Lower RMSE is better.}
\label{tab:parse-training}
\footnotesize
\setlength{\tabcolsep}{2pt}
\begin{tabular*}{\linewidth}{@{\extracolsep{\fill}}lrrrrrrrrr@{}}
\toprule
Training strategy & PDCorr & LFC $r_s$ & DirAgr & DEPrec & DEOver & AUROC & AUPRC & PDS$_{\cos}$ & RMSE$\downarrow$ \\
\midrule
Stage~1 & 0.8596 & \underline{0.7904} & \underline{0.8526} & 0.6843 & 0.6679 & 0.7134 & 0.8211 & \textbf{0.9657} & 0.01080 \\
Continued pretraining & \textbf{0.8650} & 0.7835 & 0.8505 & \underline{0.6873} & \underline{0.6713} & \underline{0.7228} & \underline{0.8259} & \underline{0.9605} & \textbf{0.01053} \\
Multi-omics joint training & \underline{0.8621} & \textbf{0.7984} & \textbf{0.8588} & \textbf{0.6964} & \textbf{0.6871} & \textbf{0.7409} & \textbf{0.8384} & 0.9589 & \underline{0.01065} \\
\bottomrule
\end{tabular*}
\end{table}

\end{document}